\documentclass{article} %
\usepackage{iclr2027_conference,times}

\usepackage{amsmath,amsfonts,bm}

\def\eqref#1{equation~\ref{#1}}

\def\1{\bm{1}}

\DeclareMathAlphabet{\mathsfit}{\encodingdefault}{\sfdefault}{m}{sl}
\SetMathAlphabet{\mathsfit}{bold}{\encodingdefault}{\sfdefault}{bx}{n}

\usepackage{hyperref}
\usepackage{url}

\usepackage[utf8]{inputenc}
\usepackage[T1]{fontenc}
\usepackage{microtype}

\usepackage{amsmath,amssymb,amsfonts}
\usepackage{dsfont}
\usepackage{nicefrac}
\usepackage{pifont}
\usepackage{marvosym}
\usepackage{tabularx}

\usepackage{booktabs}
\usepackage{multirow}
\usepackage{mathtools}
\usepackage{adjustbox}
\usepackage[table]{xcolor}
\usepackage{graphicx}
\usepackage{subcaption}
\usepackage{wrapfig}
\usepackage{algorithm}
\usepackage{algpseudocode}
\usepackage{enumitem}
\usepackage{xspace}
\usepackage[capitalise,noabbrev]{cleveref}
\usepackage[most]{tcolorbox}
\usepackage{multicol}
\usepackage{tikz}

\definecolor{thinkc}{HTML}{3E8E41}   %
\definecolor{callc}{HTML}{E07B00}    %
\definecolor{ansc}{HTML}{D4A017}     %
\definecolor{vidc}{HTML}{2F5DA8}     %
\definecolor{trc}{HTML}{7B3FA0}      %

\newtcolorbox{promptbox}[1]{
  enhanced, width=\linewidth, arc=2mm, boxrule=0.5pt,
  colback=gray!5, colframe=gray!45, colbacktitle=gray!5, coltitle=black,
  title={#1}, fonttitle=\sffamily\bfseries\small, halign title=center,
  titlerule=0pt, toptitle=3pt, bottomtitle=0pt,
  left=7pt, right=7pt, top=3pt, bottom=5pt,
  fontupper=\sffamily\footnotesize\raggedright, halign=left, before skip=4pt, after skip=6pt}

\newcommand{\tthink}[1]{\mbox{\textcolor{thinkc}{\textbf{\textit{#1}}}}}
\newcommand{\tcall}[1]{\mbox{\textcolor{callc}{\textbf{\textit{#1}}}}}
\newcommand{\tans}[1]{\mbox{\textcolor{ansc}{\textbf{\textit{#1}}}}}
\newcommand{\tvid}[1]{\mbox{\textcolor{vidc}{\textbf{\textit{#1}}}}}
\newcommand{\ttr}[1]{\mbox{\textcolor{trc}{\textbf{\textit{#1}}}}}
\newcommand{\xo}[1]{\textless #1\textgreater}          %
\newcommand{\xc}[1]{\textless /#1\textgreater}         %
\newcommand{\qq}[1]{\textquotedbl #1\textquotedbl}     %
\newcommand{\ph}[1]{\mbox{\rmfamily\{#1\}}}           %

\definecolor{qOurs}{HTML}{1D5FA8}
\definecolor{qBase}{HTML}{5B6270}
\definecolor{qEv}{HTML}{E0A100}
\definecolor{qOk}{HTML}{2F8F4E}
\definecolor{qBad}{HTML}{C4412F}
\definecolor{qMuted}{HTML}{6B7280}
\definecolor{qText}{HTML}{1F2937}
\definecolor{qRail}{HTML}{E3E6EB}
\definecolor{qPanel}{HTML}{F5F6F8}
\providecommand{\cmark}{\ding{51}}
\providecommand{\xmark}{\ding{55}}
\newcommand{\qH}{\fontsize{8}{9.6}\selectfont}
\newcommand{\qB}{\fontsize{7}{8.5}\selectfont}
\newcommand{\qS}{\fontsize{5.8}{6.9}\selectfont}
\newlength{\qF}
\newlength{\qgap}
\newlength{\qrail}
\newlength{\qcolsep}
\newlength{\qactw}
\newlength{\qstepsep}
\tikzset{qnum/.style={circle,fill=qOurs,text=white,inner sep=0pt,minimum size=11pt,font=\sffamily\qS\bfseries},
  qnumb/.style={circle,fill=qBase,text=white,inner sep=0pt,minimum size=11pt,font=\sffamily\qS\bfseries},
  qnumtl/.style={circle,fill=qOurs,text=white,inner sep=0.3pt,minimum size=6.5pt,font=\sffamily\fontsize{4.6}{5}\selectfont\bfseries}}
\newcommand{\qhl}[1]{\textcolor{qOurs!85!black}{\bfseries #1}}
\newcommand{\qerr}[1]{\textcolor{qBad}{\bfseries #1}}
\newcommand{\qchip}[3]{\tikz[baseline=(c.base)]\node[#1,rounded corners=1.6pt,inner xsep=2.4pt,inner ysep=1.3pt,
  font=\sffamily\qS\bfseries,text=#2](c){#3};}
\newcommand{\qans}[3]{\tikz[baseline=(c.base)]\node[draw=#1,fill=#1!8,rounded corners=1.6pt,inner xsep=2.2pt,inner ysep=1pt,
  font=\sffamily\qB\bfseries,text=#1](c){#2\,#3};}
\newcommand{\qiou}[3]{\tikz[baseline=(c.base)]\node[draw=#1,fill=#1!8,rounded corners=1.6pt,inner xsep=2.2pt,inner ysep=1.1pt,
  font=\sffamily\qS,text=#1](c){#2 \textbf{IoU #3}};}
\newcommand{\qstopchip}{\qchip{fill=qOurs}{white}{STOP}}
\newcommand{\qstopb}{\qchip{fill=qBase}{white}{STOP}}
\newcommand{\qfinal}[1]{{\qB\bfseries\color{qText}Answer\ }#1}
\newcommand{\qlook}[3]{\qchip{fill=qOurs!10,draw=qOurs}{qOurs}{LOOK #1}\hspace{4pt}{\qB\bfseries\color{qOurs}#2}\hspace{4pt}{\qS\color{qMuted}#3}}
\newcommand{\qlookb}[3]{\qchip{fill=qBase!10,draw=qBase}{qBase}{LOOK #1}\hspace{4pt}{\qB\bfseries\color{qBase}#2}\hspace{4pt}{\qS\color{qMuted}#3}}
\newcommand{\qlookbad}[3]{\qchip{fill=qBad!10,draw=qBad}{qBad}{LOOK #1}\hspace{4pt}{\qB\bfseries\color{qBad}#2}\hspace{4pt}{\qS\color{qMuted}#3}}
\newcommand{\qoverview}[1]{\qchip{draw=qMuted}{qMuted}{NO CALL}\hspace{4pt}{\qS\color{qMuted}#1}}
\newcommand{\qfr}[4]{\begin{minipage}[t]{#1}\vspace{0pt}\centering\setlength{\fboxsep}{0pt}%
  \setlength{\fboxrule}{1pt}\ifnum#4=1 \fcolorbox{qEv}{qEv}{\includegraphics[width=\dimexpr#1-2pt\relax]{#2}}%
  \else\fcolorbox{qRail}{qRail}{\includegraphics[width=\dimexpr#1-2pt\relax]{#2}}\fi\par\nointerlineskip\vspace{1.2pt}%
  {\qS\color{qMuted}#3}\end{minipage}}
\newcommand{\qhead}[2]{\noindent\qchip{fill=qOurs}{white}{#1}\par\vspace{2.5pt}{\qH\bfseries\color{qText}#2}\par\vspace{3pt}}
\newcommand{\qsw}[1]{\tikz[baseline=-0.6ex]\fill[#1](0,-0.06)rectangle(0.36,0.06);}
\newcommand{\qlegendev}{\tikz[baseline=-0.6ex]\fill[qEv!28](0,-0.1)rectangle(0.36,0.1);\,annotated evidence\hspace{8pt}%
  \tikz[baseline=-0.6ex]\draw[qEv,line width=1pt](0,-0.1)rectangle(0.36,0.1);\,frame inside the evidence}
\newcommand{\qlegend}[1]{{\qS\color{qMuted}\qsw{qOurs}\,CIGO window\hspace{8pt}\qsw{qBase}\,#1 window\hspace{8pt}%
  \qlegendev\hspace{8pt}\textcolor{qBad}{\bfseries red}: #1 error}}
\newenvironment{qexample}{\begin{minipage}{\linewidth}\sffamily\raggedright}{\end{minipage}}
\newsavebox{\qbox}\newsavebox{\qsb}\newlength{\qsh}
\newcommand{\qrow}[7]{\sbox{\qsb}{\begin{minipage}[t]{\dimexpr\linewidth-\qrail-#6-\qcolsep\relax}\vspace{0pt}\raggedright\qB #4\end{minipage}%
  \hspace{\qcolsep}\begin{minipage}[t]{#6}\vspace{0pt}\raggedright #5\end{minipage}}%
  \setlength{\qsh}{\dimexpr\ht\qsb+\dp\qsb\relax}%
  \noindent\begin{tikzpicture}[baseline={(0,0)}]\path[use as bounding box](0,0)rectangle(\qrail,-\qsh);
  \ifnum#7=1 \draw[#2,line width=1pt](0.19cm,-0.2cm)--(0.19cm,{-\qsh-\qstepsep-0.05cm});\fi
  \node[#1] at (0.19cm,-0.19cm){#3};\end{tikzpicture}\usebox{\qsb}\par\vspace{\qstepsep}}
\newcommand{\qroww}[5]{\sbox{\qsb}{\begin{minipage}[t]{\dimexpr\linewidth-\qrail\relax}\vspace{0pt}\raggedright\qB #4\end{minipage}}%
  \setlength{\qsh}{\dimexpr\ht\qsb+\dp\qsb\relax}%
  \noindent\begin{tikzpicture}[baseline={(0,0)}]\path[use as bounding box](0,0)rectangle(\qrail,-\qsh);
  \ifnum#5=1 \draw[#2,line width=1pt](0.19cm,-0.2cm)--(0.19cm,{-\qsh-\qstepsep-0.05cm});\fi
  \node[#1] at (0.19cm,-0.19cm){#3};\end{tikzpicture}\usebox{\qsb}\par\vspace{\qstepsep}}
\newenvironment{qcigo}{\begin{lrbox}{\qbox}\begin{minipage}{\dimexpr\linewidth-10pt\relax}\sffamily\raggedright
  {\qH\bfseries\color{qOurs}CIGO}\hspace{5pt}{\qS\color{qMuted}reasoning before each action (verbatim), the action, and frames it returned}\par\vspace{4pt}}%
  {\end{minipage}\end{lrbox}\noindent\begin{tikzpicture}\node[draw=qOurs!45,fill=qOurs!3,rounded corners=3pt,
  inner sep=4.5pt]{\usebox{\qbox}};\end{tikzpicture}}
\newcommand{\qstep}[4]{\qrow{qnum}{qOurs!35}{#1}{#2}{#3}{\qactw}{#4}}
\newcommand{\qstepw}[3]{\qroww{qnum}{qOurs!35}{#1}{#2}{#3}}
\newenvironment{qbase}[1]{\begin{lrbox}{\qbox}\begin{minipage}{\dimexpr\linewidth-10pt\relax}\sffamily\raggedright
  {\qH\bfseries\color{qBase}#1}\hspace{5pt}{\qS\color{qMuted}reasoning before each action (verbatim), the action, and frames it returned}\par\vspace{4pt}}%
  {\end{minipage}\end{lrbox}\noindent\begin{tikzpicture}\node[draw=qBase!35,fill=qPanel,rounded corners=3pt,
  inner sep=4.5pt]{\usebox{\qbox}};\end{tikzpicture}}
\newcommand{\qbstep}[4]{\qrow{qnumb}{qBase!35}{#1}{#2}{#3}{\qactw}{#4}}
\newcommand{\qbstepw}[3]{\qroww{qnumb}{qBase!35}{#1}{#2}{#3}}

\newcommand{\eg}{\textit{e.g.,}\xspace}
\newcommand{\ie}{\textit{i.e.,}\xspace}
\newcommand{\ours}{\textsc{CIGO}\xspace}
\newcommand{\lookact}{\texttt{LOOK}\xspace}
\newcommand{\stopact}{\texttt{STOP}\xspace}

\providecommand{\msd}[2]{\phantom{\sdtxt{#2}}#1{\color{black!55}\sdtxt{#2}}}

\newcommand{\hd}[2]{\shortstack{#1\\[1pt]{\scriptsize\itshape #2}}}
\newcommand{\hdd}[3]{\shortstack{#1\\#2\\[1pt]{\scriptsize\itshape #3}}}
\definecolor{gaingreen}{RGB}{0,128,60}
\newcommand{\rep}{\rlap{$^{*}$}}
\providecommand{\pq}[1]{{\tiny\itshape #1\%}}
\providecommand{\ratio}[1]{\textit{#1}$\times$}
\providecommand{\rationg}[1]{\textcolor{gray}{\textit{#1}$\times$}}

\newcommand{\faqq}[1]{\textcolor{teal}{\textbf{Q:} #1}}
\newcommand{\faqa}{\textcolor{black!60}{\textbf{A:}}}

\title{Teaching Video Agents When and Where to \\ Look with Counterfactual Information Gain}

\author{%
  \textbf{Yijie Ding} \quad
  \textbf{Yuxiao Qu} \quad
  \textbf{Gunjan Dhanuka} \quad
  \textbf{Yonatan Bisk} \quad
  \textbf{Leena Mathur} \\[6pt]
  Carnegie Mellon University \\
  \texttt{\{jamesdin,yuxiaoq,gdhanuka,ybisk,lmathur\}@cs.cmu.edu}
}

\iclrfinalcopy
\begin{document}

\maketitle
\lhead{Accepted as a conference paper at ICLR 2027}

\begin{abstract}

Video agents that actively retrieve fine-grained visual evidence during reasoning have demonstrated strong potential for long video understanding. However, frame retrieval can incur high context token costs, and irrelevant retrieval can introduce noise that reduces model performance. An efficient agent must, therefore, decide \emph{when to look} (whether to retrieve additional evidence or answer directly) and \emph{where to look} (which video segment to retrieve). 
Existing methods for training video agents typically reward tool calls based on answer correctness, annotation matching, or judge scores; these rewards do not directly capture the marginal benefit of an additional tool call over answering directly, given what the agent already knows.
We propose Counterfactual Information Gain Policy Optimization (\ours), a reinforcement learning framework that teaches video agents when to look and where to look. From the same reasoning prefix, we sample counterfactual rollouts in which the agent either (1) reasons and answers directly or (2) issues a single retrieval tool call before answering. \ours  rewards each continuation based on its \emph{counterfactual information gain}, measured by comparing the log-probability of the ground-truth answer relative to the other continuations from the same prefix.
Our experiments demonstrate that \ours achieves the highest performance on four of six benchmarks among compared open-source methods, using only 4.8K training samples and no supervised fine-tuning. 
We find that agents trained with \ours adapt their tool use to the available visual evidence; \ours-trained agents make 1.3--4.4$\times$ more tool calls  when the video overview is insufficient to answer the question than when it is sufficient, whereas existing agents exhibit similar tool-calling rates across both groups. We find that \ours retrieves evidence that improves answer correctness more
and demonstrates competitive performance–cost trade-offs
compared to open-weight baselines. Our code is available at: 
\begin{center}
    \url{https://github.com/Jamesding000/CIGO}.
\end{center}

\end{abstract}

\section{Introduction}

\begin{figure}[t]
  \centering
  \includegraphics[width=1.0\linewidth]{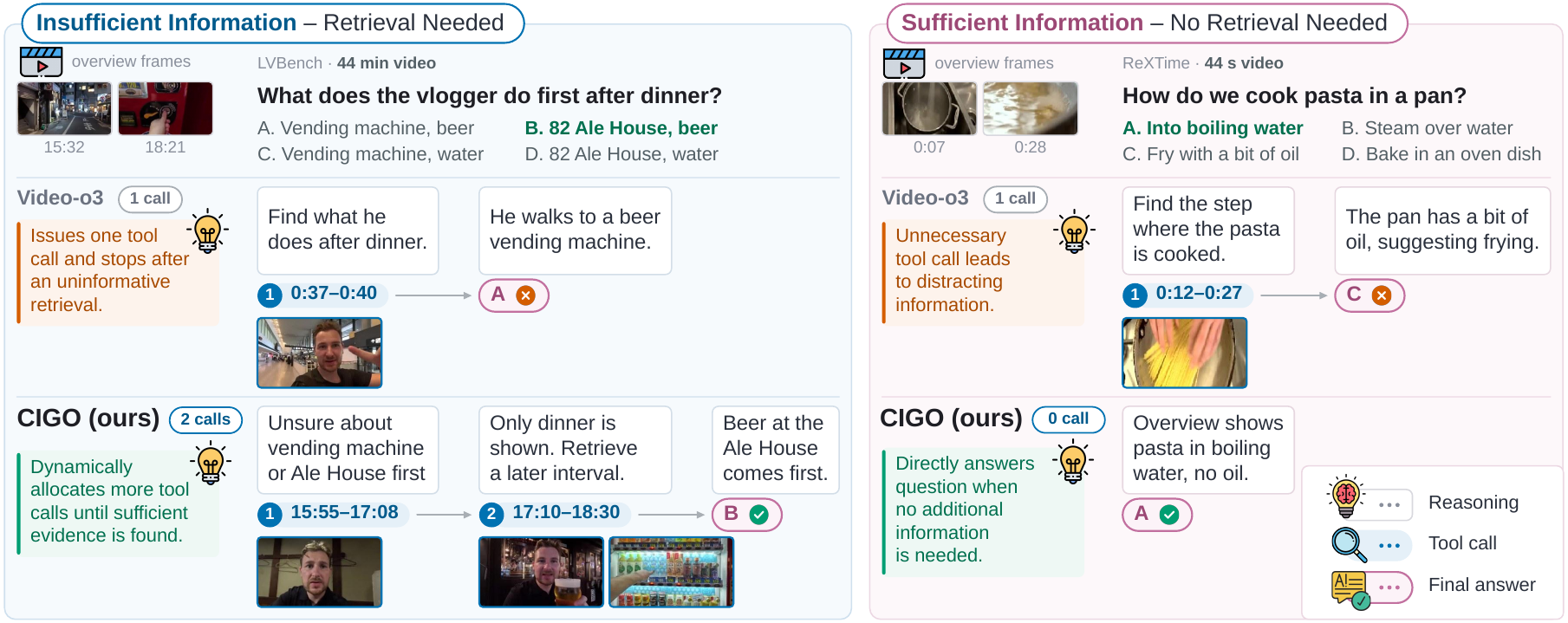}
  \caption{Counterfactual Information Gain Policy Optimization (\ours) teaches video agents \textit{when} and \textit{where} to retrieve  evidence. Left: an uninformative retrieval call can lead an agent to answer questions prematurely without enough evidence, whereas a \ours-trained agent retrieves information until useful evidence is found. Right: when an agent already has sufficient evidence, an unnecessary retrieval can lead to failure, while a \ours-trained agent chooses not to retrieve and answers directly.}
  \label{fig:teaser}
\end{figure}
\raggedbottom

LLM agents with tool calling abilities have shown great success in addressing increasingly complex queries over long reasoning horizons~\citep{guo2025deepseek, jaech2024openai, yao2022react}. Similar techniques have been applied to develop video agents for long video understanding; these agents iteratively call visual evidence retrieval tools before answering questions and have been shown to surpass static video agents that rely on a fixed set of sampled frames~\citep{vital, video-o3, longvt}. However, scaling video agents remains challenging due to the computational cost of visual retrieval and the potential for irrelevant information to interfere with reasoning. Each retrieval can expand the agent's context by thousands of tokens~\citep{qiu2026longvideo, wang2026adatooler}, and irrelevant retrievals can distract the model from relevant information~\citep{wu2025visual, sharma2024losing, fastv}. We observe that the retrieval behavior of existing video agents often does not adapt to the evidence available for each question (\Cref{subsec:in-depth-analysis}), as illustrated in~\Cref{fig:teaser}. Redundant tool calls can incur high token costs and hinder video agents' performance. Therefore, our paper studies the following question: \emph{how can we train video agents to acquire the information necessary to answer a query under a limited retrieval budget?}

Efficient evidence-seeking behavior for video agents involves two coupled decisions: (1) \emph{when to look}, in which the agent must determine whether existing video evidence is sufficient to answer the query or whether a new retrieval turn is needed; and (2) \emph{where to look}, in which the agent must maximize the information obtained from each tool call by retrieving relevant video intervals. Achieving both goals simultaneously is non-trivial due to the following considerations:

\begin{enumerate}[label=(\roman*), leftmargin=*, itemsep=2pt, topsep=2pt, parsep=0pt]
    \item \textbf{Rewarding improvements in information sufficiency:} Typical methods leverage semantic similarity or predefined ground-truth annotations to reward tool calls. However, when the provided video tokens are already sufficient to answer the question, a full match with the ground truth can assign a high reward to tool calls that are unnecessary.
    \item \textbf{Rewarding the decision:} Existing video agent methods use precomputed labels, external models, or trained stopping networks to judge the necessity of tool calls. However, these methods do not compare against alternative actions that could be taken from the same state.
\end{enumerate}
Given these considerations, we propose \textbf{C}ounterfactual \textbf{I}nformation \textbf{G}ain Policy \textbf{O}ptimization (\textbf{\ours}), an RL framework that teaches video agents \textit{when to look} and \textit{where to look} simultaneously. Our key idea is to reward tool calls based upon their marginal information gain relative to alternative decisions from the same state. To achieve this, we sample counterfactual rollouts from the same reasoning prefix that either (1) reason and answer directly or (2) issue a single retrieval tool call before answering. 
To reward tool calls based on whether the existing context is sufficient, we measure the information gain with a frozen reference model to compute how much each continuation raises the log-probability of the ground-truth answer, compared with  other continuations from the same prefix.
Under this construction, the agent learns stopping decisions based on the marginal benefit of calling a tool versus answering directly, and the agent learns to retrieve more informative visual evidence by comparing alternative retrieval actions.

Across six video understanding benchmarks spanning question answering and temporal grounding, \ours improves over its base model by +0.7--7.6 points and achieves the best results among compared open-source methods on Video-MME, MLVU, LongVideoBench and Video-MMMU, using only 4.8K training samples and no SFT. Beyond accuracy, \ours learns to call tools based on whether the existing evidence is sufficient. \ours answers 65.6\% of questions without a tool call and calls the tool 1.3--4.4$\times$ more often when the overview is insufficient, whereas existing video agents call tools at nearly the same rate in both cases. \ours also retrieves more useful and better-localized evidence and achieves competitive performance--cost trade-offs against open-weight baselines. 

\newpage
Our key contributions are as follows:
\begin{itemize}
    \item We introduce Counterfactual Information Gain Policy Optimization, an RL framework that uses counterfactual information gain to  learn \textit{when} and \textit{where} to retrieve visual evidence. 
    \item We present \ours-8B, trained from Qwen3-VL-8B-Thinking on 4.8K samples, achieving the highest performance among compared open-source baselines on four benchmarks.
    \item We contribute empirical findings demonstrating that \ours-trained video agents learn adaptive retrieval behavior, allocating more tool calls when needed, retrieving more useful evidence, and achieving competitive performance--cost trade-offs.
\end{itemize}

\section{Related Work}

\paragraph{Agentic long video understanding.} 
Agentic long video understanding has evolved from prompting LLM agents to retrieve evidence on demand~\citep{wang2024videoagent,zhi2025videoagent2}, to training them to interleave reasoning with native visual tool calls~\citep{vital,longvt,video-o3}. Training signals include retrieval relevance and temporal localization~\citep{video-mtr,longvt}, navigation efficiency~\citep{qiu2026longvideo}, or sustained tool interaction~\citep{zhao2026pyvision}. Follow-up work explores self-recovery~\citep{zhong2026scout}, parallel tool calls~\citep{paravt}, or a decoupled multi-agent design with specialized roles~\citep{qiu2026videoseal}. Despite improved overall performance, these methods can generate unnecessary tool calls when the context already supports the answer, increasing compute costs and reducing performance. Our work specifically focuses on learning tool-call decisions based on the marginal value of additional visual evidence.

\paragraph{Credit assignment for tool agents.}
Outcome-based RL trains agents to interleave reasoning and tool use~\citep{jin2025search}, but trajectory-level rewards do not directly identify which calls improve the answer. 
Prior methods compute finer-grained credit through Monte Carlo value estimates~\citep{kazemnejad2024vineppo}, grouping actions from repeated states~\citep{feng2026group}, or intermediate search supervision~\citep{zheng2025stepsearch}. 
Information-gain methods remove the need for additional turn-level annotations or costly Monte Carlo estimation by crediting each turn with the increase in the model's likelihood of the correct answer~\citep{igpo,xie2026tips,dou2026cigpo}. 
Counterfactual variants have scored next actions with factual versus masked feedback~\citep{kong2026infopo} or rewarded evidence-conditioned reasoning~\citep{guo2026contextual}.
These methods credit a tool call by the information gain measured along its own trajectory, but do not compare it with alternative actions from the same state. They therefore do not reveal whether the call was necessary or whether a different call would have been more informative. \ours  explicitly samples counterfactual actions from a fixed context,
enabling fine-grained credit assignment based on counterfactual information gain.

\paragraph{Learning when to stop.} Deciding whether to acquire additional information or stop is a common challenge for agents, from asking clarifying questions~\citep{zhang2025clarify} to searching for evidence~\citep{search-o1}.
{}
One line of work rewards or penalizes information seeking based on predefined necessity labels~\citep{wang2026adatooler,cigask}. Another learns to stop from offline trajectories, using counterfactual continuations with verbal rationales~\citep{liu2025cart} or action-value estimates of stopping versus continuing~\citep{park2025stoprag,du2026stare}.
Rather than relying on necessity labels or a separately trained value model, \ours compares the information gain of counterfactual rollouts that stop or retrieve once from the same state.

\section{Method}

\begin{figure}[t]
  \centering
  \includegraphics[width=\linewidth]{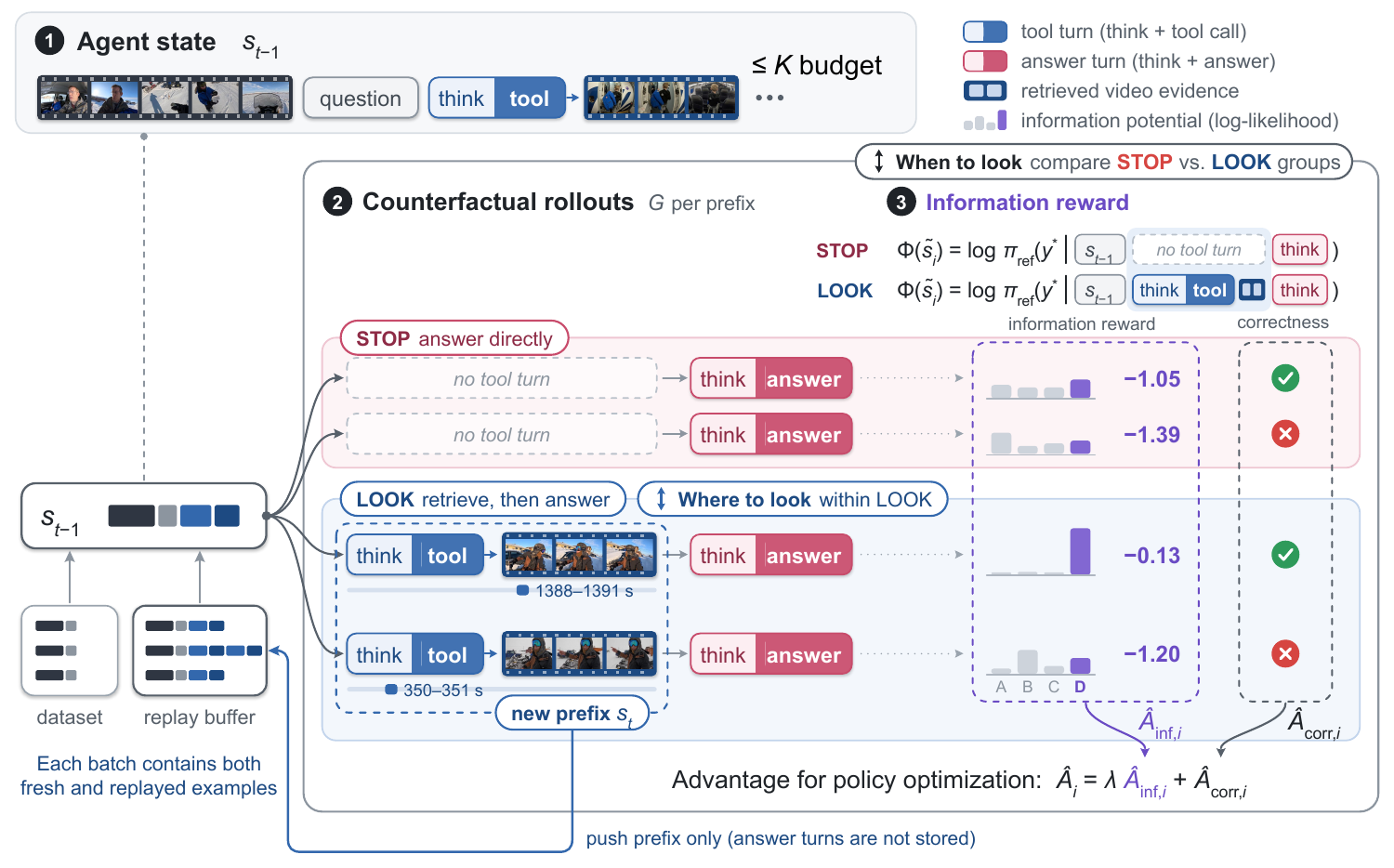}
  \caption{Overview of Counterfactual Information Gain Policy Optimization (\ours). Given an agent state, \ours samples $G$ counterfactual rollouts from the same reasoning prefix. \stopact rollouts answer questions directly, while \lookact rollouts retrieve an additional video interval before answering. Each rollout is evaluated using its information potential and answer correctness to compute advantages for policy optimization. $K$ denotes the retrieval turn budget.}
  \label{fig:method}
\end{figure}

\paragraph{Overview.} \ours formulates video reasoning as an iterative process where, at each turn, the agent decides whether a tool call has marginal value given its current context (\Cref{subsec:problem-formulation}). During training, \ours samples counterfactual rollouts from the same reasoning prefix, each with at most one additional tool call (\Cref{subsec:counterfactual-rollouts}). Continuations are then credited by the relative increase in information potential, a frozen reference model's confidence in the correct answer (\Cref{subsec:information-potential-reward}). During training, the agent learns single-step decisions from sampled context prefixes; at inference time, the agent applies these decisions iteratively until it answers or reaches its tool budget (\Cref{subsec:training-and-inference}). The full \ours method is illustrated in~\Cref{fig:method}.

\vspace{5pt}
\subsection{Problem Formulation}
\label{subsec:problem-formulation}
We formulate agentic video reasoning as a Markov decision process. The input $x = (q, V_{\text{init}})$ consists of a textual query $q$ and uniformly sampled frames $V_{\text{init}}$. At each turn $t$, the policy generates a reasoning trace $R_t$ followed by an action $a_t = (c_t, u_t)$, \ie $(R_t, a_t) \sim \pi_\theta(\cdot \mid s_{t-1})$. The decision $c_t \in \{\stopact, \lookact\}$ determines the content $u_t$: for \stopact, $u_t$ is the final answer $y$ and the episode ends; for \lookact, $u_t$ is a requested video interval, the tool returns frames $V_t$ uniformly sampled from it, and the context is updated as $s_t = s_{t-1} \oplus (R_t, a_t, V_t)$, with $s_0 = x$ and $\oplus$ denoting concatenation.

\paragraph{Problem Statement.} We study evidence retrieval under a limited budget, where the agent maximizes answer correctness using at most $K$ retrieval turns. Following~\citet{liu2025cart}, we optimize
\begin{equation}
\max_{\pi_\theta} \;
\mathbb{E}_{(x, y^\ast) \sim \mathcal{D},\, \tau \sim \pi_\theta(\cdot \mid x)} \left[
\sum_{t=1}^{K+1} \gamma^{t-1} \, \mathds{1}\{c_t = \stopact\} \, r(u_t, y^\ast)
\right],
\label{eq:objective}
\end{equation}
where $r(u_t, y^\ast)$ measures the correctness of the answer, and the discount $\gamma \in (0,1]$ optionally penalizes each retrieval turn before answering.

\subsection{Counterfactual Rollouts}
\label{subsec:counterfactual-rollouts}

\paragraph{Motivation.} 
Since redundant tool calls incur high token usage and can introduce noisy information, the agent must assess whether an additional tool call has a marginal benefit for the expected future outcome compared with answering the question directly.
However, existing RL methods for video agents (\eg GRPO~\citep{shao2024deepseekmath} with outcome-only or dense turn-level reward) do not measure this quantity. Since full-trajectory rollouts can diverge after the first turn, they do not necessarily allow comparisons of alternative actions from the same intermediate state. To overcome this limitation, our method compares the outcomes of \lookact and \stopact actions conditioned on the \textit{same prefix}, providing a learning signal for whether an additional tool call would be useful or not.   

\paragraph{Single-retrieval Counterfactual Rollouts.} 
Given the prefix $s_{t-1}$ with $t-1 \ge 0$ retrieval turns, the policy samples $G$ continuations, each taking one of two actions: (1) \emph{Direct-Answer} ($c_t = \stopact$), which answers from the current context without further retrieval; or (2) \emph{Retrieve-then-Answer} ($c_t = \lookact$), which issues a single retrieval $u_t$, receives frames $V_t$, and then answers:

\begin{equation}
\tau =
\begin{cases}
s_{t-1} \oplus (R_t, a_t), & \text{if } c_t = \stopact,\\[2pt]
s_{t-1} \oplus (R_t, a_t, V_t) \oplus (R_{t+1}, a_{t+1}), & \text{if } c_t = \lookact,\; c_{t+1} = \stopact.
\end{cases}
\label{eq:rollouts}
\end{equation}

By comparing the outcomes of these counterfactual actions, the model learns to assess the expected benefit of executing an additional tool call, in order to make better tool-use decisions.

In practice, to enforce  termination behavior in the second turn of the \lookact branch, we append a prompt cue (\Cref{app:prompts}) after the tool's retrieval results to indicate whether any tool-call budget remains. During training, the cue allows at most one tool call per continuation. 

\subsection{Information Potential Reward}
\label{subsec:information-potential-reward}

\paragraph{Motivation.} 
Correctness rewards often provide insufficient supervision for learning \emph{where to look}, since alternative tool calls often receive the same rewards and yield no learning signal for distinguishing among them.
{}
Therefore, we credit each continuation by the information gain it provides about the answer, relative to counterfactual actions taken from the same prefix.

\paragraph{Information potential.} To score a continuation, we measure how confident a frozen reference model $\pi_{\text{ref}}$ is in the correct answer given its context $s$: $\Phi(s) = \log \pi_{\text{ref}}(y^\ast \mid s)$. We call $\Phi(s)$ the \emph{information potential} of $s$ as it is expected to increase when the context contains more relevant evidence for the correct answer~\citep{igpo}.  We compute $\Phi(s)$ with the frozen reference model $\pi_{\text{ref}}$ instead of the actor policy $\pi_{\theta}$ being trained, since using a moving target causes instability and optimization difficulties~\citep{mnih2015human, lillicrap2015continuous}.

\paragraph{Counterfactual information gain.}
We assign each continuation an information reward equal to its information potential just before the final answer, $r_{\text{inf},i} = \Phi(\tilde{s}_i)$, where $\tilde{s}_i$ is continuation $\tau_i$ without its final answer. We normalize this reward within the group and call the resulting advantage the \emph{counterfactual information gain}: how much more continuation $i$ raises the information potential than the counterfactual actions (either answer directly or retrieve elsewhere) from the same prefix. Because all $G$ continuations branch from the same prefix $s_{t-1}$, their shared starting potential cancels in the normalization, so the normalized reward equals the normalized gain $\Delta\Phi_i = \Phi(\tilde{s}_i) - \Phi(s_{t-1})$:
\begin{equation}
\hat{A}_{\text{inf},i} = \frac{r_{\text{inf},i} - \mu(r_{\text{inf}})}{\sigma(r_{\text{inf}}) + \varepsilon} = \frac{\Delta\Phi_i - \mu(\Delta\Phi)}{\sigma(\Delta\Phi) + \varepsilon},
\label{eq:cig}
\end{equation}
where $\varepsilon$ is a small constant for training stability. Comparing alternative retrievals teaches the agent where to look, and comparing retrieval with direct answering teaches it when to look.

\paragraph{Task-specific scoring.} In practice, we instantiate $\Phi(s)$ using length-normalized token log-probabilities that are restricted to the valid option set according to the specific task, multiple-choice question answering (MCQ) or temporal grounding (TG).
For MCQ, $y^\ast$ is the correct option letter, and we renormalize its probability over the option letters. For TG, $y^\ast$ is the ground-truth interval written as text, and $\Phi$ averages the log-probabilities of the whole-second digits of its start and end times, each renormalized over the digits 0--9 (detailed in \Cref{app:task-specific-scoring}).

\subsection{Policy Optimization and Multi-turn Inference}
\label{subsec:training-and-inference}

\paragraph{Reward shaping and policy update.}
Each continuation also receives a task reward $m_i$ (\ie accuracy for MCQ, IoU for TG) or a format penalty $-1.0$ if the rollout is malformed. Since \lookact continuations answer one round later (\Cref{eq:objective}), we discount their task reward by $\gamma$. The correctness reward is defined as: 
\begin{equation}
    r_{\text{corr},i} =
    \begin{cases}
        -1, & \text{if } \tau_i \text{ is malformed},\\
        m_i, & \text{if } \tau_i \text{ is a \stopact continuation},\\
        \gamma\, m_i, & \text{if } \tau_i \text{ is a \lookact continuation}.
    \end{cases}
    \label{eq:corr-reward}
\end{equation}

In practice, we set $\gamma = 1$ to allow the agent to learn undistorted values between actions (\Cref{app:discount-factor}). The total advantage is $\hat{A}_i = \lambda\, \hat{A}_{\text{inf},i} + \hat{A}_{\text{corr},i}$
where $\hat{A}_{\text{corr},i}$ is the group-normalized $r_{\text{corr},i}$ (\Cref{eq:cig}), and $\lambda$ is a weight.
We update the policy with a variant of the clipped GRPO objective, using token-level loss and clip-higher from DAPO~\citep{yu2025dapo} (\Cref{appendix:grpo-formula}).

\paragraph{Learning decisions at every depth.}
To learn later-turn decisions, we store the state $s_t$ of each \lookact continuation in a replay buffer $\mathcal{B}$, without the thinking and answer of its second turn. Each training batch mixes fresh questions with prefixes replayed from $\mathcal{B}$, up to a fraction $\rho$ of the batch.

\paragraph{Multi-turn inference with iterative decision making.}
During inference, no counterfactual continuations are sampled. Starting from $s_0 = x$, the agent applies its learned decision at each turn under budget $K$, and must answer once the budget is exhausted. The cue appended to tool responses during training is used here as well, to state whether further calls are allowed (\Cref{app:prompts}).

\section{Experiment}

\subsection{Experiment Setup}
\label{subsec:experiment-setup}

\paragraph{Training Dataset.}
We construct our RL training dataset by collecting a mixture of data from Video-R1 (short) ~\citep{video-r1}, LongVideo-Reason (mid) ~\citep{chen2025longvila-r1}, CG-Bench (long)~\citep{chen2025cg},  and Charades-STA (short) to cover a variety of multiple choice question-answering (MCQ) and temporal grounding (TG) tasks. We apply a two-stage filtering procedure. First, since the Qwen3 base model may have been exposed to benchmark data during training, 
we query the base model four times per question without the video and remove questions it answers correctly every time.
Second, motivated by prior analyses of collapsed group advantages during GRPO ~\citep{igpo}, we perform offline filtering to remove examples for which all eight base model rollouts are either correct or all eight are incorrect. The final training dataset mixture contains 4800 samples: 303 from Video-R1, 1449 from LongVideo-Reason, 1608 from CG-Bench, 1440 from Charades-STA. Additional details are in Appendix Table~\ref{tab:data-composition}. 

\paragraph{Reinforcement Learning.}
We initialize our method on the Qwen3-VL-8B-Thinking model \citep{bai2025qwen3}, without any SFT stage. We set $\lambda = 0.5$, $\varepsilon = 10^{-2}$, and train for 1 epoch with a learning rate of $1\times10^{-5}$, rollout batch size 32, group size 8, and a 4096 token budget per turn. We pick $\rho = 0.5$ to balance the replayed and fresh examples. During training, the model receives 256 uniformly sampled initial frames and up to 64 frames per tool call, each at $224{\times}224$ resolution. We use a replay buffer capacity of 6400 prefixes with a maximum staleness of 25 steps to ensure sample diversity in the replay buffer. Training is implemented with the verl framework, and runs on 4 $\times$  NVIDIA RTX PRO 6000 for 1.5 days. Additional details are in Appendix \Cref{app:training-details}.

\paragraph{Evaluation.} We evaluate \ours \footnote{We refer to our CIGO-trained model, CIGO-8B, as CIGO throughout the experimental results and analyses.} on six video understanding benchmarks for MCQ (Video-MME~\citep{video-mme}, MLVU~\citep{mlvu}, LVBench~\citep{wang2025lvbench}, LongVideoBench~\citep{wu2024longvideobench}, Video-MMMU~\citep{video-mmu}) and TG (Charades~\citep{charades}) tasks. Following~\cite{vital}, we provide 1024 initial frames at $224{\times}224$ resolution for Video-MME, MLVU, LVBench, LongVideoBench, and 256 initial frames at $384{\times}384$ resolution for Video-MMMU and Charades-STA.
The agent is allowed at most three tool calls, each returning up to 64 frames. We evaluate Qwen3-VL-8B-Thinking under the same setting.

\subsection{Overall Performance}

Table \ref{tab:main-results} compares \ours with existing methods for video understanding. We find that \ours improves performance over its base model on all 6 benchmarks, with gains ranging from +0.7 to +7.6 points. Among the compared open-source methods, \ours achieves the highest performance on Video-MME (68.1), MLVU (72.7), LongVideoBench (63.8) and Video-MMMU (68.4), and the second-highest on LVBench (47.9). We note that \ours's performance gains are obtained by training directly from the base model with only 4,800 samples, \textit{without} using an SFT training stage and \textit{without} curating large amounts of expensive teacher-distilled reasoning trajectories. In addition, \ours outperforms existing video tool-call agents on four of six benchmarks while permitting at most 3 tool calls, in contrast with up to 8 tool calls for Video-o3 and up to 16 tool calls for VideoSEAL. Overall, our findings demonstrate the potential of \ours to improve video reasoning across diverse tasks while using a simple training paradigm, limited training data and modest retrieval budget.

\begin{table}[t]
\centering
\providecommand{\dup}[1]{{\footnotesize\textcolor{gaingreen}{+#1}}}
\providecommand{\cstack}[1]{\begin{tabular}[c]{@{}c@{}}#1\end{tabular}}
\providecommand{\minw}[2]{\ooalign{\phantom{#1}\cr\hidewidth#2\hidewidth\cr}}
\renewcommand{\msd}[2]{#1\rlap{\,\tiny\textcolor{black!55}{$\pm$#2}}}
\providecommand{\cigoband}{\rlap{\hspace*{-\tabcolsep}\textcolor{gray!15}{\smash{\rule[\dimexpr-\dp\csname @arstrutbox\endcsname-\ht\csname @arstrutbox\endcsname-\dp\csname @arstrutbox\endcsname\relax]{2\textwidth}{\dimexpr2\ht\csname @arstrutbox\endcsname+2\dp\csname @arstrutbox\endcsname\relax}}}}}
\providecommand{\src}{\rlap{$^{\dagger}$}}
\caption{\textbf{Comparison on long-video question answering and temporal grounding.}
\emph{Init.\ frames}: maximum number of input frames before any tool call; \emph{Tool budget}: maximum number of tool calls at evaluation. `--' marks settings or scores that are not reported or not applicable.
$^{*}$ marks scores that we reproduced under our evaluation protocol, $^{\dagger}$ marks scores sourced from~\cite{paravt,liu2026videotemp,ouyang2026conan}, and the rest are reported from the source papers.
The highest-performing and second highest-performing open-source results are \textbf{bolded} and \underline{underlined}. \ours results are averaged over three independent training runs, with standard deviations reported in \textcolor{black!55}{Gray}. \textcolor{gaingreen}{Green} indicates the \ours gain over the Qwen3-VL-8B-Thinking model~\citep{bai2025qwen3}.}
\label{tab:main}
\footnotesize
\setlength{\tabcolsep}{1.9pt}
\renewcommand{\arraystretch}{1.1}
\begin{adjustbox}{trim=0pt,clip,max width=\textwidth}
\begin{tabular}{l cc rc *{5}{c} c}
\toprule
\multirow{2}{*}{Method}
 & \multicolumn{2}{c}{Training} & \multicolumn{2}{c}{Evaluation}
 & \multicolumn{5}{c}{Video QA (accuracy)} & TG (mIoU) \\
\cmidrule(lr){2-3}\cmidrule(lr){4-5}\cmidrule(lr){6-10}\cmidrule(l){11-11}
 & SFT & RL & \cstack{Init.\\frames} & \cstack{Tool\\budget}
 & \cstack{\minw{\textbf{LVBench}}{\textbf{Video-}}\\\textbf{MME}} & \minw{\textbf{LVBench}}{\textbf{MLVU}} & \textbf{LVBench} & \cstack{\textbf{LongVideo}\\\textbf{Bench}} & \cstack{\textbf{Video-}\\\textbf{MMMU}} & \cstack{\textbf{Charades-}\\\textbf{STA}} \\
\midrule
\multicolumn{11}{c}{\textit{Proprietary multimodal models}} \\
\midrule
GPT-4o~\citep{hurst2024gpt} & -- & -- & -- & -- & 71.9 & 64.6 & 48.9 & 66.7 & 61.2 & -- \\
Gemini-1.5-Pro~\citep{team2024gemini} & -- & -- & -- & -- & 75.0 & -- & 33.1 & 64.0 & 53.9 & -- \\
\midrule
\multicolumn{11}{c}{\textit{Open-source multimodal models}} \\
\midrule
Qwen3-VL-8B-Thinking & \cmark & \cmark & 1024 & 0 & \underline{67.4}\rep & 72.0\rep & 45.1\rep & \underline{62.3}\rep & \underline{67.5}\rep & 49.9\rep \\
Video-R1-7B~\citep{video-r1} & \cmark & \cmark & 64 & 0 & 61.4 & 61.6\src & 36.9\src & 57.4\src & 52.4 & 35.1\src \\
VideoChat-R1-7B~\citep{li2025videochat} & \xmark & \cmark & 32 & 0 & 56.9\src & 60.5\src & 38.0\src & 54.3\src & -- & \textbf{60.8} \\ %
\midrule
\multicolumn{11}{c}{\textit{Multi-agent systems}} \\
\midrule
VideoMind-7B~\citep{liu2026videomind} & \cmark & \xmark & 150 & -- & 58.2 & 64.4 & 40.8 & 56.3 & -- & 50.2 \\
ParaVT-8B~\citep{paravt} & \cmark & \cmark & 64 & 15 & 62.1 & 65.0 & 39.8 & 60.4 & -- & 50.1 \\
VideoSEAL-8B~\citep{qiu2026videoseal} & \xmark & \cmark & 0 & 16 & 62.9 & 68.2 & \textbf{55.1} & 62.0 & -- & -- \\
\midrule
\multicolumn{11}{c}{\textit{Tool-call agents}} \\
\midrule
VITAL-7B~\citep{vital} & \cmark & \cmark & 1024 & 1 & 64.1 & -- & -- & -- & 54.2 & 59.9 \\
LongVT-7B~\citep{longvt} & \cmark & \cmark & 768 & 4 & -- & -- & 41.3 & -- & 45.4 & 23.4\src \\ %
VideoZoomer-7B~\citep{ding2026videozoomer} & \cmark & \cmark & 64 & 4 & 65.2 & 68.8 & 41.5 & 57.7 & 52.2 & -- \\
VideoTemp-o3-7B~\citep{liu2026videotemp} & \cmark & \cmark & 1024 & 2 & 64.5 & -- & 43.0 & -- & 53.2 & 57.8 \\
Video-o3-7B~\citep{video-o3} & \cmark & \cmark & 768 & 8 & 66.5 & \underline{72.1} & 47.6 & 60.5 & 51.7 & \underline{60.7} \\
Video-MTR-7B~\citep{video-mtr} & \xmark & \cmark & 40 & 2 & 62.7 & -- & 42.3 & 57.1 & -- & -- \\
\midrule
\cigoband\textbf{\ours-8B} & & & & & \msd{\textbf{68.1}}{1.1} & \msd{\textbf{72.7}}{1.1} & \msd{\underline{47.9}}{1.1} & \msd{\textbf{63.8}}{1.2} & \msd{\textbf{68.4}}{1.3} & \msd{57.5}{1.3} \\
\quad{\footnotesize $\Delta$ vs.\ Qwen3-VL-8B-Thinking} & \multirow{-2}{*}{\xmark} & \multirow{-2}{*}{\cmark} & \multirow{-2}{*}{1024} & \multirow{-2}{*}{3} & \dup{0.7} & \dup{0.7} & \dup{2.8} & \dup{1.5} & \dup{0.9} & \dup{7.6} \\
\bottomrule
\end{tabular}
\end{adjustbox}
\label{tab:main-results}
\end{table}

\subsection{Ablation Study}

We conduct an ablation study to examine the two main components within \ours: counterfactual rollouts (CF) and the information potential reward (IR). All variants share the Qwen3-VL-8B-Thinking base model, data mixture and training recipe. Results are presented in~\Cref{tab:ablation}. 

\paragraph{Effectiveness of Counterfactual Rollouts.}
To isolate the effect of counterfactual rollouts, we compare \ours with RL algorithms that use standard rollouts. GRPO + AR adds the annotation-based dense reward, GRPO + IR adds the information reward computed from the turn-level post-reasoning information gain, and IGPO~\citep{igpo} computes the post-retrieval information gain with the log-probabilities of the current policy. First, counterfactual rollouts improve performance over GRPO + IR and IGPO on all six benchmarks.
This supports our hypothesis that measuring information gain from the same prefix provides a more effective signal for tool-call decisions.
Second, RL methods with standard rollouts (\ie GRPO, GRPO + AR, GRPO + IR and IGPO) converge to an almost fixed one-call policy: over 90\% of their evaluation trajectories contain exactly one call. In contrast, \ours spreads its tool calls across zero (65.6\%), one (13.6\%), two (17.3\%) and three (3.6\%) calls.
These findings suggest that counterfactual rollouts and the information reward together help \ours learn an adaptive stopping policy instead of collapsing to one call.

\paragraph{Effectiveness of Information Potential Reward.}
To study the effect of the information potential reward, we compare \ours with CF, which uses counterfactual rollouts without IR. Adding IR improves five of six benchmarks, with the largest gains on LVBench (+2.7) and Charades-STA (+2.6 mIoU). However, GRPO + IR underperforms GRPO + AR on five of six benchmarks, 
suggesting that information rewards may be less effective when tool calls are compared across different prefixes.

\begin{table}[t]
\centering
\caption{\textbf{Ablation studies.} \emph{Base}: Qwen3-VL-8B-Thinking evaluated zero-shot. 
\emph{GRPO}: standard full-trajectory rollouts with the correctness reward. \emph{CF}: single-step counterfactual rollouts with the correctness reward. 
\emph{AR}: annotation-based dense reward, computed as the IoU between the retrieved interval and the ground-truth evidence window.
\emph{IR}: information potential reward. 
Best and second-best results among the RL variants are in \textbf{bold} and \underline{underlined}. 
}
\label{tab:ablation}
\small
\setlength{\tabcolsep}{3.5pt}
\renewcommand{\arraystretch}{1.1}
\begin{adjustbox}{max width=\linewidth}
\begin{tabular}{l *{6}{c} @{}p{12pt}@{} *{4}{c}}
\toprule
\multirow{2}{*}{Method}
 & \multicolumn{5}{c}{Video QA (accuracy)} & TG (mIoU)
 & & \multicolumn{4}{c}{Tool calls at evaluation (\%)} \\
\cmidrule(lr){2-6}\cmidrule(l){7-7}\cmidrule{9-12}
 & \hdd{Video-}{MME}{17\,min} & \hd{MLVU}{15\,min} & \hd{LVBench}{68\,min}
 & \hdd{LongVideo}{Bench}{8\,s--60\,min} & \hdd{Video-}{MMMU}{8\,min} & \hdd{Charades-}{STA}{30\,s}
 & & \hd{0}{calls} & \hd{1}{call} & \hd{2}{calls} & \hd{3}{calls} \\
\midrule
\multicolumn{12}{c}{\textit{w/o RL training (zero-shot)}} \\
\midrule
Base (w/o tool)   & 67.4 & 72.0 & 45.1 & 62.3 & 67.5 & 49.9 & & 100  & --   & --  & --  \\
Base (w/ tool) & 67.4 & 71.1 & 44.6 & 61.1 & 63.2 & 26.1 & & 54.8 & 43.4 & 0.9 & 0.9 \\
\midrule
\multicolumn{12}{c}{\textit{w/o counterfactual rollouts}} \\
\midrule
GRPO        & 66.1 & 71.4 & 43.5 & 61.6 & 67.8 & 53.8 & & 3.3 & 94.1 & 1.1 & 1.5  \\
GRPO + AR   & \underline{67.8} & \textbf{73.0} & \underline{47.6} & \underline{63.7} & \underline{68.7} & 55.7 & & 3.7 & 94.1 & 0.9 & 1.2 \\
GRPO + IR   & 65.3 & 70.7 & 44.4 & 62.2 & 66.5 & 56.3 & & 7.5 & 91.1 & 0.6 & 0.8 \\
IGPO & 65.6 & 71.5 & 45.1 & 62.6 & 67.8 & \underline{56.7} & & 5.4 & 92.6 & 0.9 & 1.2 \\
\midrule
\multicolumn{12}{c}{\textit{w/o information reward}} \\
\midrule
CF                        & 66.3 & 71.6 & 45.2 & 62.9 & \textbf{68.9} & 54.9 & & 8.6  & 86.1 & 1.0  & 4.3 \\
\midrule
\textbf{\ours} (CF + IR)  & \textbf{68.1} & \underline{72.7} & \textbf{47.9} & \textbf{63.8} & 68.4 & \textbf{57.5} & & 65.6 & 13.6 & 17.3 & 3.6 \\
\bottomrule
\end{tabular}
\end{adjustbox}
\end{table}

\subsection{Tool Call Behavior Analysis}
\label{subsec:in-depth-analysis}

In this section, we study the following questions: \emph{(1) Does a video agent trained with \ours \lookact more often when the available information is insufficient?} and \emph{(2) Is the evidence it retrieves more useful for answering the question?}
For both questions, we compare \ours with three open-weight agents: Video-o3-7B~\citep{video-o3}, VideoTemp-o3-7B~\citep{liu2026videotemp}, and ParaVT-8B~\citep{paravt}. To study tool-use under the same initial information, all agents receive an overview of up to 256 initial frames, and each keeps the tool-call budget from its original paper. We evaluate on 200 random examples each from ReXTime~\citep{chen2024rextime} and LVBench~\citep{wang2025lvbench}, which provide ground-truth time segments for the correct answers.

\begin{wraptable}{r}{0.5\linewidth}
    \centering
    \vspace{-12pt}
    \captionsetup{font=small,skip=3pt}
    \caption{\textbf{Tool-call count by information sufficiency.} 
    Results are measured on 200 examples per dataset.
    }
    \label{tab:tool-necessity}
    \footnotesize
    \setlength{\tabcolsep}{3pt}
    \renewcommand{\arraystretch}{1.08}
    \adjustbox{max width=\linewidth}{%
    \begin{tabular}{lcccc}
    \toprule
    & Sufficient & \multicolumn{2}{c}{Insufficient} & \\
    \cmidrule(lr){2-2}\cmidrule(lr){3-4}
    Agent & \shortstack{Overview\\suffices} & \shortstack{Evidence\\helps} & \shortstack{Neither\\suffices} & Ratio\,$\uparrow$ \\
    \midrule
    \rowcolor{gray!12}
    \textit{LVBench} & \pq{20.5} & \pq{45.5} & \pq{34.0} & \\
    Video-o3       & 0.93 & 1.02 & 1.02 & \rationg{1.10} \\
    VideoTemp-o3   & 1.38 & 1.41 & 1.38 & \rationg{1.01} \\
    ParaVT         & 2.52 & 2.81 & 3.06 & \rationg{1.16} \\
    \textbf{\ours} & 1.03 & 1.30 & 1.46 & \textbf{\ratio{1.33}} \\
    \midrule
    \rowcolor{gray!12}
    \textit{ReXTime} & \pq{58.0} & \pq{27.0} & \pq{15.0} & \\
    Video-o3       & 0.94 & 1.02 & 1.00 & \ratio{1.07} \\
    VideoTemp-o3   & 0.16 & 0.18 & 0.12 & \rationg{1.00} \\
    ParaVT         & 4.31 & 4.13 & 4.44 & \rationg{0.98} \\
    \textbf{\ours} & 0.09 & 0.49 & 0.23 & \textbf{\ratio{4.41}} \\
    \bottomrule
    \end{tabular}}
    \vspace{-40pt}
\end{wraptable}

\paragraph{Tool-call adaptivity.}
We examine whether agents call a tool more often when the overview is insufficient to answer a question. We treat an example as sufficient if the initial video frames are enough to answer it reliably and the ground-truth evidence does not help. Otherwise, we classify the overview as insufficient, warranting further tool calls. To determine this, we measure the success rate of a reference model (Qwen3-VL-8B-Thinking, 16 rollouts) with the overview alone ($SR_0$) and with the ground-truth evidence window added ($SR_1$), and treat a success rate of at least $\kappa=0.75$ as reliable. We partition the evaluation set into the following three groups:

\vspace{-5pt}
\begin{itemize}[leftmargin=*,itemsep=0pt]
\item \textbf{Evidence helps (insufficient)}: $SR_1 > SR_0$. \\ The ground-truth evidence raises success rate.
\item \textbf{Overview suffices (sufficient)}: $SR_1 \le SR_0$ and $SR_0 \ge \kappa$. The ground-truth evidence does not raise the success rate, and the overview alone answers the question reliably.
\item \textbf{Neither suffices (insufficient)}: $SR_1 \le SR_0$ and $SR_0 < \kappa$. Neither the overview nor the ground-truth window answers the question reliably. Even though the ground truth evidence does not improve the reference model's success rate in this group, additional retrieval may be reasonable because the agent cannot determine in advance whether it will be helpful. 
\end{itemize}

We therefore measure the \emph{tool allocation ratio}: the mean number of calls on information-insufficient questions divided by that on information-sufficient questions. As seen in \Cref{tab:tool-necessity}, most baseline agents call the tool at nearly the same rate in every group, whereas \ours allocates more tool calls when information is insufficient (\eg $1.33\times$ on LVBench, and $4.41\times$ on ReXTime). This suggests that \ours trains video agents to adapt tool use to the sufficiency of the available visual evidence.

\begin{wraptable}{r}{0.5\linewidth}
    \centering
    \vspace{-12pt}
    \captionsetup{font=small,skip=3pt}
    \caption{\textbf{Quality of retrieved evidence.} $\Delta$SR: increase in a reference model's success rate when given the retrieved evidence. mIoU and R@0.5: overlap between the retrieved and ground-truth windows.}
    \label{tab:retrieval-quality}
    \footnotesize
    \setlength{\tabcolsep}{0pt}
    \renewcommand{\arraystretch}{1.08}
    \begin{tabular*}{\linewidth}{@{\extracolsep{\fill}}lcccccc@{}}
    \toprule
    & \multicolumn{3}{c}{LVBench} & \multicolumn{3}{c}{ReXTime} \\
    \cmidrule(lr){2-4}\cmidrule(l){5-7}
    Agent & \scriptsize{$\Delta$SR} & \scriptsize{mIoU} & \scriptsize{R@0.5} & \scriptsize{$\Delta$SR} & \scriptsize{mIoU} & \scriptsize{R@0.5} \\
    \midrule
    Video-o3      & $-$0.0 & 5.4 & 5.5 & 1.9 & 12.2 & 11.0 \\
    VideoTemp-o3  & $-$0.8 & 2.1 & 1.5 & 0.3 & 7.7  & 4.0 \\
    ParaVT        & $-$0.2 & 4.0 & 3.5 & 2.1 & 4.7  & 2.0 \\
    \textbf{\ours} & \textbf{1.7} & \textbf{8.6} & \textbf{7.5} & \textbf{2.3} & \textbf{29.4} & \textbf{22.0} \\
    \midrule
    \textit{GT window} & \textit{11.4} & \textit{100.0} & \textit{100.0} & \textit{3.4} & \textit{100.0} & \textit{100.0} \\
    \bottomrule
    \end{tabular*}
    \vspace{-10pt}
\end{wraptable}

\paragraph{Tool-call utility and localization.}
We next study whether \ours helps video agents learn \textit{where} to retrieve information from videos. To fairly evaluate the quality of retrieved evidence, we make each agent execute a tool call and measure two metrics: (1) the improvement in a reference model's ability to answer questions when given the retrieved evidence ($\Delta SR$) and (2) the temporal overlap between the retrieved video interval and the ground-truth evidence window (mIoU and R@0.5). As shown in~\Cref{tab:retrieval-quality}, \ours results in video agents that achieve the strongest retrieval quality across all metrics on both LVBench (+1.7 $\Delta SR$, 8.6 mIoU) and ReXTime (+2.3 $\Delta SR$, 29.4 mIoU). This indicates that \ours can help video agents learn to retrieve intervals that are more useful for task success and better aligned with the ground-truth evidence.

\begin{wrapfigure}{r}{0.50\linewidth}
    \centering
    \vspace{-20pt}
    \captionsetup{font=small,skip=3pt}
    \includegraphics[width=\linewidth]{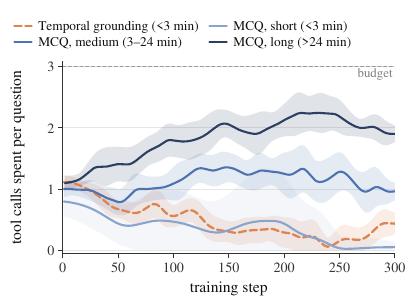}
    \caption{\textbf{Number of tool calls over training.}}
    \label{fig:call-dynamics}
    \vspace{-20pt}
\end{wrapfigure}

 \paragraph{Training dynamics.}
We examine how the agent's tool calling behavior evolves during training. As shown in ~\Cref{fig:call-dynamics}, we find that \ours  differentiates retrieval behavior according to task type and video duration. \ours allocates more tool calls to  MCQ examples in longer videos, while exhibiting lower retrieval on short videos. 
Overall, these training dynamics indicate that \ours helps agents gradually learn an adaptive retrieval policy, rather than converging to a fixed number of tool calls.

\begin{figure}[t]
\centering
\includegraphics[width=\linewidth]{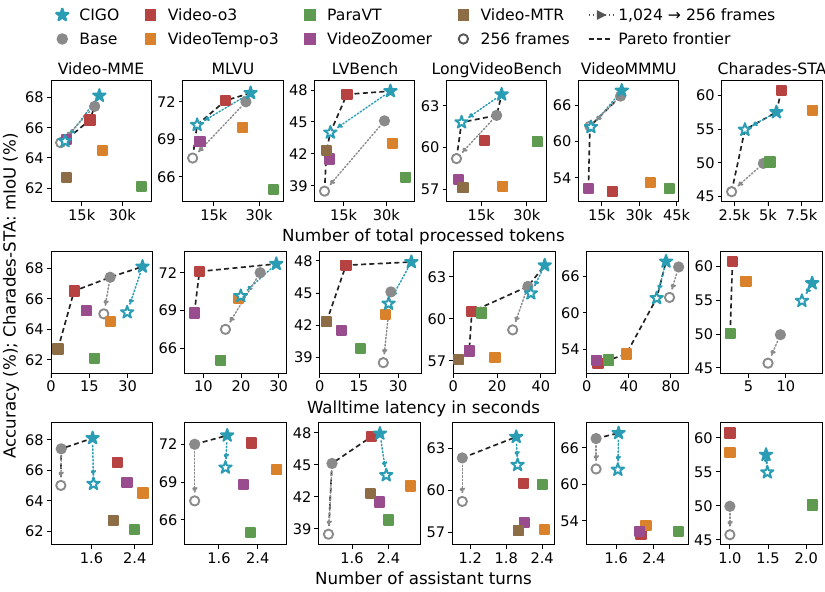}
\caption{\textbf{Model performance vs.\ inference cost.} Top: total processed tokens per question (input and generated). Middle: inference latency (seconds) per question on one L40S GPU with batch size 1. Filled markers use the default visual budget and hollow markers use a reduced setting. Dotted arrows link the two budgets of the same model; the dashed line denotes the Pareto frontier.}
\label{fig:cost}
\end{figure}

\subsection{Inference Cost}
\label{subsec:inference-cost}
We further study whether the adaptive tool allocation behavior leads to improved inference efficiency. We compare \ours with five open-weight agents (Video-o3, VideoTemp-o3, ParaVT, VideoZoomer and Video-MTR), and evaluate \ours and the base model in two settings: the default setting of \Cref{subsec:experiment-setup}, and a reduced setting with 256 initial frames at $224^2$ on all datasets. \Cref{fig:cost} reports costs from three aspects: (1) \textbf{total tokens processed}, including input and generated (breakdown in \Cref{fig:token-breakdown}); (2) \textbf{wall-clock latency}, with batch size 1 on one L40S GPU; and (3) \textbf{number of assistant turns}, to capture the turn-level overhead.

\vspace{-5pt}
\paragraph{\ours lies on the accuracy--token Pareto frontier.} 
\ours only incurs a modest increase in usage compared to the base model due to the efficient retrieval policy. 
Comparing with the 8B baseline ParaVT, \ours processes 21.5k tokens, whereas ParaVT reaches 37.1k tokens per question. 

\vspace{-5pt}
\paragraph{Latency is dominated by generated reasoning rather than visual tokens.} \ours lies at the high-accuracy end of the accuracy--latency frontier on five datasets. Reducing the overview from 1,024 to 256 frames cuts \ours's processed tokens by 2.4$\times$ on Video-MME but its latency by only 17\%. \ours's latency is higher than that of most baselines because it generates more text tokens per turn, which is inherited from the base Thinking model, whereas most baselines are post-trained from instruct models (\eg Qwen2.5-VL-7B-Instruct).

\paragraph{\ours achieves high turn-level efficiency.}
On four datasets, \ours is the most accurate agent while using the fewest assistant turns among tool-using agents. On Charades-STA, \ours initiates more turns on average compared to existing agents (\eg Video-o3). 
A prevailing approach for teaching agents adaptive tool calling is to curate demonstrations that answer short-video grounding directly and use tools on long videos~\citep{vital, liu2026videotemp, video-o3, paravt}. In contrast, \ours learns from the marginal value of tool calls during training and selectively retrieves additional evidence, achieving higher mIoU than the base model.

\section{Conclusion}

We introduced Counterfactual Information Gain Policy Optimization (\ours), an RL framework for teaching video agents \textit{when} and \textit{where} to retrieve additional visual evidence during video reasoning. \ours branches counterfactual rollouts from the same reasoning
prefix and rewards each tool call by the information gain it provides, compared to answering directly.
Comparing retrieval against direct answering teaches the agent \textit{when} further retrieval is worthwhile,
while comparing alternative retrievals teaches it \textit{where} to look. Experiments on six benchmarks show that \ours improves over its base model and achieves competitive
results against existing strong video understanding models. Our analyses show that \ours helps video agents avoid collapsing to fixed tool-use patterns and learn adaptive retrieval behaviors. Furthermore, \ours retrieves evidence with higher utility and demonstrates competitive performance--cost trade-offs compared to open-weight baselines.

\section*{Acknowledgement}
We thank Arshika Lalan, Brad Chen, Guan-Wei Wu, Ricky Yuan, Yi Qun Heng and Wei Bin Au Yeong for discussions on video understanding agents. Leena Mathur acknowledges support from the SoftBank Group-Arm Fellowship. Yuxiao Qu gratefully acknowledges the support of the Amazon AI PhD Fellowship. 

\section*{AI Use Disclosure}
In this work, we used generative AI tools to assist in implementing methods, monitoring experiments, and proofreading text. Accordingly, in the submission, we selected the following item from the dropdown menu for AI Use Disclosure: "Yes, for research ideation or execution. Details are described in the paper". Because this category combines research ideation and execution, we clarify that our use was limited to research execution; we did not use generative AI tools for research ideation. We have not used generative AI tools to help develop theoretical models or conceptual frameworks, propose or refine hypotheses, design or provide feedback on research methodology or experiments, assist with translation, clean and reformat datasets, support qualitative and thematic data analysis, or interpret results. We note that generating synthetic data sets, formulating mathematical claims, providing critical ingredients for proving mathematical claims, and assisting in the writing of proofs are not applicable to this work. We used generative AI tools (coding agents) to help in figure creation before manually finalizing layouts and content. We have manually reviewed all AI-assisted work. LLM-generated code was fully verified and tested for correctness by human researchers. 

\bibliography{iclr2027_conference}
\bibliographystyle{iclr2027_conference}

\clearpage

\appendix

\section{Method Details}
\label{subsec:appendix-method-details}

\subsection{Implementation Details for Single-Retrieval Counterfactual Rollouts}
\label{app:single-retrieval}

We provide additional implementation details below for the counterfactual rollout procedure. 

\begin{itemize}[leftmargin=*, label={}, itemsep=6pt]
\item \faqq{Are \stopact/\lookact decisions sampled freely, or is each group required to contain both actions?}\\
\faqa{} We sample actions directly from the policy without enforcing a particular distribution of 
tool call actions within each group. In Appendix \Cref{app:forced-branching}, we show that requiring each group to contain both \stopact and \lookact actions reduces performance.

\item \faqq{What happens if all eight continuations choose the same action?}\\
\faqa{} We keep the group, and advantages are computed based on the differences in correctness and information potential across continuations, without a direct comparison between \stopact and \lookact.

\item \faqq{What happens if the model ignores the ``must answer'' instruction and issues another tool call?}\\
\faqa{} The continuation is treated as malformed and receives a correctness reward of $-1$. This discourages the model from making over-budget tool calls and improves instruction following.

\item \faqq{Does the one-call budget mean one additional retrieval from the sampled prefix?}\\
\faqa{} Yes. A continuation may make one additional tool call if the prefix contains fewer than $K$ calls. If the prefix already contains $K$ calls, the remaining budget is 0, and any additional tool call incurs a penalty for the model.

\item \faqq{How does advantage normalization handle groups with zero reward variance?}\\
\faqa{} Following \cite{shao2024deepseekmath}, we set zero advantage when all rewards in a group are equal.

\item \faqq{How is the information advantage computed for malformed continuations?}\\
\faqa{} A malformed continuation yields no measurable information potential, so its information advantage is set to 0, and it receives only the $-1$ format penalty.

\end{itemize}

\subsection{Rationale for discount factor formulation}
In~\Cref{subsec:training-and-inference}, we introduce an optional discount factor for the correctness reward. We restrict discounting to the correctness reward for two reasons.
\begin{enumerate}[label=(\roman*), leftmargin=*, itemsep=2pt, topsep=2pt, parsep=0pt]
    \item When \stopact and \lookact continuations receive identical positive task rewards, setting $\gamma < 1$ favors \stopact in the absence of additional information gain. When both continuations receive zero task rewards, their relative advantages depend on undiscounted information gain, preserving the incentive to retrieve additional evidence when direct answering fails.
    \item Information gain can be negative. If two rollouts lower the model's log-probability of the ground-truth answer by the same amount, discounting the information gain would assign a smaller penalty to the rollout with a tool call than to the one that answers directly. This could incentivize the agent to defer unhelpful actions to later turns, a form of reward hacking. Prior work ~\citep{igpo,xie2026tips} has similarly disabled discounting ($\gamma = 1.0$) for the information reward.
\end{enumerate}

\subsection{Task-specific Information Potential Computation}
\label{app:task-specific-scoring}

In practice, we compute $\Phi(s)$ using length-normalized token log-probabilities over a task-specific set of valid tokens  $\mathcal{C}$ for multiple-choice question answering (MCQ) or temporal grounding (TG):
\begin{equation}
    \Phi(s) =
    \begin{cases}
        \log \bar{\pi}_{\mathcal{O}}(y^\ast \mid s), & \text{MCQ},\\[6pt]
        \dfrac{1}{|\mathcal{J}|} \displaystyle\sum_{j \in \mathcal{J}} \log \bar{\pi}_{\mathcal{N}}\big(y^\ast_j \mid s,\, y^\ast_{<j}\big), & \text{TG},
    \end{cases}
    \qquad
    \bar{\pi}_{\mathcal{C}}(c \mid \cdot) = \frac{\pi_{\text{ref}}(c \mid \cdot)}{\sum_{c' \in \mathcal{C}} \pi_{\text{ref}}(c' \mid \cdot)}.
    \label{eq:potential}
\end{equation}
For MCQ, $y^\ast$ is a single option token from the set of valid options $\mathcal{O}$. For TG, $y^\ast$ is the ground-truth interval written as \texttt{``The event happens in $T_s$ - $T_e$ seconds.''} $\mathcal{J}$ includes only the whole-second digit positions of $T_s$ and $T_e$, and $\mathcal{N} = \{0, \dots, 9\}$.

\subsection{Formula for Policy Optimization}
\label{appendix:grpo-formula}
\textbf{Policy Optimization.} Based on the counterfactual rollouts, we optimize the policy using a variant of the clipped GRPO objective. Following~\citet{yu2025dapo}, we apply (1) \emph{token-level policy gradient loss}: since \lookact continuations are typically longer than \stopact continuations, we apply no per-rollout length normalization, which would bias the token updates due to length; and (2) \emph{clip-higher}: to better maintain exploration during policy updates. Formally, the objective is as follows:
\begin{equation}
\label{eq:grpo_objective}
\begin{aligned}
\mathcal{J}_{\text{GRPO}}(\theta) ={} & \mathbb{E}_{s_{t-1}, \, \{o_i\}_{i=1}^G \sim \pi_{\theta_{\text{old}}}(\cdot \mid s_{t-1})} \Biggl[ \frac{1}{\sum_{i=1}^{G} |o_i|} \sum_{i=1}^{G} \sum_{k=1}^{|o_i|} \min \Biggl( \frac{\pi_\theta(o_{i,k} \mid s_{t-1}, o_{i,<k})}{\pi_{\theta_{\text{old}}}(o_{i,k} \mid s_{t-1}, o_{i,<k})} \hat{A}_{i}, \\[4pt]
& \quad \operatorname{clip}\left( \frac{\pi_\theta(o_{i,k} \mid s_{t-1}, o_{i,<k})}{\pi_{\theta_{\text{old}}}(o_{i,k} \mid s_{t-1}, o_{i,<k})}, \, 1-\epsilon_{\text{low}}, \, 1+\epsilon_{\text{high}} \right) \hat{A}_{i} \Biggr) - \beta \, \mathbb{D}_{\text{KL}}(\pi_\theta \parallel \pi_{\text{ref}}) \Biggr],
\end{aligned}
\end{equation}
where $s_{t-1}$ is a fresh input $s_0 = x$ or a prefix replayed from $\mathcal{B}$.

\begin{table}[t]
\centering
\small
\setlength{\tabcolsep}{5pt}
\caption{\textbf{RL training data composition.}
Top: rows per source dataset and each dataset's share of the 4{,}800 training rows. We obtain the training set by applying two filtering stages, keeping examples where (1) the base model does not get all attempts correct when no video frames are input, and (2) the base model does not get all correct or all wrong in the eight rollouts. Finally, we keep at most 3 questions per video.
Bottom: number and percentage of multiple-choice questions by video length.}
\label{tab:data-composition}

\begin{tabular}{l cccc c}
\toprule
 & LongVideo-Reason & CG-Bench & Video-R1 & Charades-STA & Total \\
\midrule
Task             & MCQ   & MCQ   & MCQ  & TG    & -- \\
Selected         & 1{,}449 & 1{,}608 & 303 & 1{,}440 & 4{,}800 \\
Share (\%)       & 30.2  & 33.5  & 6.3  & 30.0  & 100.0 \\
\bottomrule
\end{tabular}

\vspace{6pt}

\begin{tabular}{l cccc c}
\toprule
Video length & $<$2 min & 2--30 min & 30--60 min & $>$1 h & Total \\
\midrule
MCQ rows                    & 491  & 2{,}061 & 753  & 55  & 3{,}360 \\
Share, training (\%)        & 14.6 & 61.3    & 22.4 & 1.6 & 100.0 \\
\bottomrule
\end{tabular}
\end{table}

\section{Training Implementation Details}
\label{app:training-details}

\paragraph{Training Data Composition.} Using the filtering pipeline described in~\Cref{subsec:experiment-setup}, we obtain 4,800 questions from three multiple-choice video QA datasets (LongVideo-Reason, CG-Bench and Video-R1) and from Charades-STA for temporal grounding. \Cref{tab:data-composition} details the training data composition. Most multiple-choice questions come from videos lasting 2--60 minutes (83.7\%).

\paragraph{Configuration.} \Cref{tab:rl-hyperparameters} details the hyperparameters used for RL training.

\begin{table}[h]
\centering
\caption{\textbf{RL training configuration.}}
\label{tab:rl-hyperparameters}
\small
\begin{tabular}{@{}ll@{}}
\toprule
\textbf{Setting} & \textbf{Value} \\
\midrule
Initial policy / reference model  & Qwen3-VL-8B-Thinking \\
Training questions                & 4{,}800 \\
Prompts per step / group size     & 32 / 8 \\
Optimizer, learning rate          & AdamW, $1\times10^{-5}$ \\
KL loss coefficient               & 0.01 \\
Clipping range                    & $\epsilon_{\mathrm{low}}=0.2$, $\epsilon_{\mathrm{high}}=0.28$ \\
Rollout temperature               & 1.0 \\
Max tool calls / tokens per turn  & 3 / 4{,}096 \\
Information reward weight $\lambda$ & 0.5 \\
Replayed-prefix share per batch   & 0.5 \\
Hardware                          & 4 $\times$ RTX PRO 6000 (96\,GB) \\
\bottomrule
\end{tabular}
\end{table}

\section{Comparison with Related Methods}
\subsection{Component Comparisons in Algorithm Design}
\label{app:algo-comparison}

\Cref{tab:algo-comparison} compares \ours with existing related methods. \ours samples counterfactual \stopact and \lookact continuations from the same prefix and assigns credit based on their relative information gain and answer correctness. The other methods either credit a tool call based on the information gain along the same trajectory or rely on external supervision for termination decisions.

\begin{table}[t]
\centering
\footnotesize
\caption{\textbf{Methodology Comparisons.} \textcolor{teal}{Teal}: where \ours differs from existing methods. $\Phi_\pi(s)=\log \pi(y^*\mid s)$; $s_t$: state after turn $t$ (question, video and all turns so far, including reasoning); $o_t$: observation (retrieved evidence) of turn $t$; $\tilde{s}_i$: state after continuation $i$ from the shared prefix $s_{t-1}$.}
\label{tab:algo-comparison}
\renewcommand{\arraystretch}{1.2}
\newcolumntype{P}[1]{>{\raggedright\arraybackslash}p{#1\linewidth}}
\setlength{\tabcolsep}{4pt}
\begin{tabular}{@{}P{0.11}P{0.17}P{0.17}P{0.19}P{0.26}@{}}
\toprule
& IGPO & CIGPO & CaRT & \textbf{\ours} \\
\midrule
Rollout start & Question & Question & Prefixes selected offline where the decision changes the outcome & \textcolor{teal}{Policy-sampled prefixes from a replay buffer} \\
Compared rollouts & Full trajectories to the final answer & Full trajectories to the final answer & Counterfactual trajectories from each selected prefix & \textcolor{teal}{STOP (direct answer) vs.\ LOOK (one call, then answer) from the same prefix} \\
Credit & Gain over the previous turn: $\Phi_{\pi_\theta}(s_t)-\Phi_{\pi_\theta}(s_{t-1})$ & Gain over the previous evidence: $\Phi_{\pi_{\text{ref}}}(q,o_{\le t})-\Phi_{\pi_{\text{ref}}}(q,o_{<t})$ & Match to an external stop/continue label: $\mathds{1}[a_t=a_t^{\text{ext}}]$ & \textcolor{teal}{Gain relative to the other actions from the same state: $\Phi_{\pi_{\text{ref}}}(\tilde{s}_i)$ or equivalently after group normalization, $\Phi_{\pi_{\text{ref}}}(\tilde{s}_i)-\Phi_{\pi_{\text{ref}}}(s_{t-1})$} \\
Scorer & Current policy & Frozen reference & External model & Frozen reference \\
Training & RL & RL & SFT (RL variant) & RL \\
Learned Behaviors & What to retrieve & What to retrieve & When to stop & \textcolor{teal}{When to stop and what to retrieve} \\
\bottomrule
\end{tabular}
\end{table}

\subsection{Performance Comparison}
\label{app:igpo}

\paragraph{Setup.} We reproduce IGPO~\citep{igpo} with the same base model, prompts, training setup, tool call budgets and evaluation protocol as \ours; only the rollouts and the reward differ. IGPO samples standard multi-turn rollouts until the model terminates. Following the official implementation, after each tool response we append IGPO's forced answer prefix and compute the mean log-probability of the ground-truth tokens under the current policy, using the same log-probability computation specified in~\Cref{eq:potential}. However, the turn reward is the change in this score from the previous turn. The final turn also receives the outcome reward. Outcome and information rewards are normalized separately, and returns are computed with $\gamma=1$. 

\paragraph{Results.} \Cref{tab:igpo} shows that the reproduction of IGPO improves over GRPO on four of six benchmarks, with gains of up to +2.9 on Charades-STA. \ours outperforms IGPO on all six benchmarks by +0.6 to +2.8 points. Both IGPO and GRPO make exactly one tool call on most questions (92.6\% and 94.1\%, respectively). In contrast, \ours answers 65.6\% of questions directly, calls the retrieval tool once on 13.6\% of questions, and calls twice or more on 20.9\% of questions. These findings suggest that comparing counterfactual rollouts from the same prefix helps the model learn adaptive stopping behavior.

\begin{table}[h]
\centering
\caption{IGPO reproduced with the same base model, data and budget. Calls: share of questions over all six benchmarks. \textcolor{teal}{Teal}: improvements over IGPO.}
\label{tab:igpo}
\begin{adjustbox}{max width=\linewidth}
\begin{tabular}{@{}lccccccc@{}}
\toprule
Method & Video-MME & MLVU & LVBench & LongVideoBench & Video-MMMU & Charades-STA & Calls 0 / 1 / $\geq$2 (\%) \\
\midrule
GRPO & 66.1 & 71.4 & 43.5 & 61.6 & 67.8 & 53.8 & 3.3 / 94.1 / 2.6 \\
IGPO & 65.6 & 71.5 & 45.1 & 62.6 & 67.8 & 56.7 & 5.4 / 92.6 / 2.1 \\
\ours & \textbf{68.1} & \textbf{72.7} & \textbf{47.9} & \textbf{63.8} & \textbf{68.4} & \textbf{57.5} & 65.6 / 13.6 / 20.9 \\
\midrule
$\Delta$ (\ours $-$ IGPO) & \textcolor{teal}{+2.5} & \textcolor{teal}{+1.2} & \textcolor{teal}{+2.8} & \textcolor{teal}{+1.2} & \textcolor{teal}{+0.6} & \textcolor{teal}{+0.8} & \\
\bottomrule
\end{tabular}
\end{adjustbox}
\end{table}

\section{Extended Ablation Studies}
\label{app:additional-ablation-studies}

\subsection{Discount Factor}
\label{app:discount-factor}
\Cref{tab:gamma} compares discount factors. We observe that with $\gamma < 1$, tool use collapses within 50 training steps. Specifically, the agent answers directly on 99.1\% ($\gamma = 0.95$) and 100\% ($\gamma = 0.85$) of questions. When both branches answer correctly, discounting the correctness reward promotes direct answering. We hypothesize that this preference can outweigh the information gain associated with retrieval. Therefore, we use $\gamma = 1.0$ in our default configuration, allowing information gain to distinguish between continuations with identical correctness rewards.

\begin{table}[t]
\centering
\small
\setlength{\tabcolsep}{4pt}
\caption{\textbf{Effect of the discount factor $\gamma$.} Agent performance and share of evaluation questions with 0--3 tool calls. }
\label{tab:gamma}
\begin{tabular}{l ccc cccc c}
\toprule
& \multicolumn{3}{c}{Score} & \multicolumn{4}{c}{Questions with $k$ calls (\%)} & \\
\cmidrule(lr){2-4}\cmidrule(lr){5-8}
Setting & Video-MME & LVBench & Charades-STA & 0 & 1 & 2 & 3 & Mean calls \\
\midrule
Base (no tools)          & 67.4 & 45.1 & 49.9 & 100  & --   & --   & --  & --   \\
\midrule
$\gamma = 1.0$ (\ours)   & \textbf{68.1} & \textbf{47.9} & \textbf{57.5} & 65.6 & 13.6 & 17.3 & 3.6 & 0.59 \\
$\gamma = 0.95$ & 67.6 & 46.8 & 55.7 & 99.1 & 0.9  & 0    & 0   & 0.01 \\
$\gamma = 0.85$          & 67.2 & 46.5 & 54.4 & 100  & 0    & 0    & 0   & 0.00 \\
\bottomrule
\end{tabular}
\end{table}

\subsection{Post-retrieval vs  Post-rationale information reward}
\label{app:phi-point}

We also implement and evaluate a CIGO variant that assigns the information reward after retrieval, before further reasoning (referred to as the post-retrieval CIGO variant). We  normalize information rewards only across LOOK continuations and assign an information advantage of 0 to STOP continuations. In this formulation, the correctness reward provides supervision for \emph{when to look}, while the information reward distinguishes among alternative retrieval actions as supervision for \emph{where to look}. 

\textbf{Results.}
We find that the post-retrieval CIGO variant outperforms the default post-rationale variant on all six benchmarks (+0.4 to +1.6 points). However, the post-retrieval CIGO variant calls tools far more often, answering only 12.5\% of questions directly compared with 65.6\% of questions answered directly by the default variant. 
This difference may occur because, in the default formulation, a \stopact continuation can receive a positive information advantage when reasoning alone yields greater information gain than alternative retrievals, while in the post-retrieval variant, \stopact continuations receive zero information advantage. Measuring evidence-only information gain is therefore another effective instantiation of our framework. We keep the post-rationale variant as our CIGO default because it enables substantially more selective tool use at a small cost in accuracy.

\begin{table}[h]
\centering
\caption{Where $\Phi$ is scored. Post-rationale (default) scores after the continuation's reasoning; post-retrieval scores right after the retrieved frames. Charades-STA reports mIoU. Calls: share of questions with $k$ tool calls over all six benchmarks.}
\label{tab:phi-point}
\begin{adjustbox}{max width=\linewidth}
\begin{tabular}{@{}lcccccccccc@{}}
\toprule
 & \multicolumn{6}{c}{Score} & \multicolumn{4}{c}{Questions with $k$ calls (\%)} \\
\cmidrule(lr){2-7} \cmidrule(l){8-11}
$\Phi$ scored & Video-MME & MLVU & LVBench & LongVideoBench & Video-MMMU & Charades-STA & 0 & 1 & 2 & 3 \\
\midrule
Base model & 67.4 & 72.0 & 45.1 & 62.3 & 67.5 & 49.9 & -- & -- & -- & -- \\
Post-rationale (default) & 68.1 & 72.7 & 47.9 & 63.8 & 68.4 & 57.5 & 65.6 & 13.6 & 17.3 & 3.6 \\
Post-retrieval & \textbf{68.9} & \textbf{73.1} & \textbf{48.7} & \textbf{64.4} & \textbf{69.6} & \textbf{59.1} & 12.5 & 85.1 & 1.2 & 1.3 \\
\bottomrule
\end{tabular}
\end{adjustbox}
\end{table}

\subsection{Free vs.\ forced sampling in counterfactual rollouts}
\label{app:forced-branching}

We evaluate a forced-branching variant in which, for each group of eight continuations, we require two continuations to select \stopact and two to select \lookact, while sampling the remaining four freely. We find that forced branching reduces performance by 1.4-2.4 points across all six benchmarks, relative to free sampling (\Cref{tab:forced-branching}).

\begin{table}[h]
\centering
\small
\caption{Free vs.\ forced STOP/LOOK branching. Forced: in each group of 8, 2 continuations are forced to STOP, 2 to LOOK, and 4 are sampled freely.}
\label{tab:forced-branching}
\begin{adjustbox}{max width=\linewidth}
\begin{tabular}{@{}lcccccc@{}}
\toprule
Branching & Video-MME & MLVU & LVBench & LongVideoBench & Video-MMMU & Charades-STA \\
\midrule
Forced & 66.3 & 70.3 & 45.7 & 62.4 & 66.3 & 55.9 \\
Free (\ours) & \textbf{68.1} & \textbf{72.7} & \textbf{47.9} & \textbf{63.8} & \textbf{68.4} & \textbf{57.5} \\
\bottomrule
\end{tabular}
\end{adjustbox}
\end{table}

\section{Extended Tool Call Decision Analysis}

We investigate how performance gains of CIGO over the base Qwen3-VL-8B-Thinking model vary with the number of tool calls at inference time. \Cref{tab:calls} groups the questions of each benchmark by the number of calls \ours makes at inference, and compares \ours with the base model (no tools) on each group. We make the following observations.

\textbf{\ours makes more tool calls to retrieve evidence on harder questions.} \ours answers 44--82\% of questions directly. Across all six benchmarks, the base model scores 5.6-24.5 points lower on questions for which CIGO retrieves additional evidence than on questions CIGO answers directly.

\textbf{Performance gains are concentrated among questions for which CIGO uses tools.} On questions with at least one tool call, \ours outperforms the base model on five of six benchmarks, with gains of +6.6 points on Video-MME, +10.4 points on LVBench, +7.9 points on LongVideoBench, +22.1 mIoU on Charades-STA, and +1.9 points on MLVU. On Video-MMMU, where CIGO uses tools on only 17.6\% of questions, performance decreases by  2.0 points. On questions answered directly, \ours outperforms the base model on Charades-STA (+3.5) and Video-MMMU (+1.5), but underperforms on Video-MME ($-$1.7), MLVU ($-$0.3), LVBench ($-$7.1), and LongVideoBench ($-$6.1).

\begin{table}[t!]
\centering
\providecommand{\few}[1]{\textcolor{black!45}{#1}}
\providecommand{\gain}[1]{\textcolor{gaingreen}{+#1}}
\providecommand{\loss}[1]{\textcolor{red!70!black}{$-$#1}}
\caption{\textbf{Accuracy of \ours by number of tool calls at evaluation.} We group the questions in each benchmark by how many times \ours calls the tool, and show the percentage of questions in each group. We then compare \ours with the base model Qwen3-VL-8B-Thinking without tools (Base) on the same questions, using accuracy (\%) for QA and mIoU (\%) for Charades-STA. The best score is \textbf{bolded}. $\Delta$ represents the \textcolor{gaingreen}{gain} or \textcolor{red!70!black}{drop} of \ours over the base model. \few{Gray} indicates that scores are noisy due to less than 1\% of the questions in the group.}
\label{tab:calls}
\small
\setlength{\tabcolsep}{4pt}
\setlength{\aboverulesep}{0pt}
\setlength{\belowrulesep}{0pt}
\renewcommand{\arraystretch}{1.25}
\begin{adjustbox}{max width=\linewidth}
\begin{tabular}{c *{3}{>{\columncolor{gray!12}}c ccc}}
\toprule
\multirow{2}{*}{Calls} & \multicolumn{4}{c}{Video-MME} & \multicolumn{4}{c}{LVBench} & \multicolumn{4}{c}{Charades-STA} \\
\cmidrule(lr){2-5}\cmidrule(lr){6-9}\cmidrule(lr){10-13}
 & \% & \ours & Base & $\Delta$ & \% & \ours & Base & $\Delta$ & \% & \ours & Base & $\Delta$ \\
\midrule
0   & 70.4 & 72.9 & \textbf{74.6} & \loss{1.7}  & 43.6 & 43.1 & \textbf{50.2} & \loss{7.1}  & 77.6 & \textbf{54.6} & 51.1 & \gain{3.5} \\
1   & 8.3  & \textbf{59.4} & 53.8 & \gain{5.6}  & 13.4 & \textbf{53.4} & 41.0 & \gain{12.4} & 14.6 & \textbf{70.5} & 47.8 & \gain{22.7} \\
2   & 19.2 & \textbf{55.6} & 49.6 & \gain{6.0}  & 31.4 & \textbf{48.1} & 41.6 & \gain{6.5}  & 7.3  & \textbf{61.9} & 41.4 & \gain{20.5} \\
3   & 2.1  & \textbf{56.1} & 40.4 & \gain{15.7} & 11.7 & \textbf{58.6} & 39.8 & \gain{18.8} & \few{0.5} & \few{\textbf{67.8}} & \few{38.2} & \few{+29.6} \\
\midrule
All & 100  & \textbf{68.1} & 67.4 & \gain{0.7}  & 100  & \textbf{47.9} & 45.1 & \gain{2.8}  & 100  & \textbf{57.5} & 49.9 & \gain{7.6} \\
\midrule[\heavyrulewidth]
\multirow{2}{*}{Calls} & \multicolumn{4}{c}{MLVU} & \multicolumn{4}{c}{LongVideoBench} & \multicolumn{4}{c}{Video-MMMU} \\
\cmidrule(lr){2-5}\cmidrule(lr){6-9}\cmidrule(lr){10-13}
 & \% & \ours & Base & $\Delta$ & \% & \ours & Base & $\Delta$ & \% & \ours & Base & $\Delta$ \\
\midrule
0   & 60.3 & 76.1 & \textbf{76.4} & \loss{0.3}  & 45.8 & 64.2 & \textbf{70.3} & \loss{6.1}  & 82.4 & \textbf{72.9} & 71.4 & \gain{1.5} \\
1   & 13.8 & \textbf{76.0} & 74.1 & \gain{1.9}  & 25.0 & \textbf{68.9} & 57.2 & \gain{11.7} & 7.5  & \textbf{48.5} & 47.0 & \gain{1.5} \\
2   & 19.4 & \textbf{65.4} & 63.2 & \gain{2.2}  & 26.2 & \textbf{60.6} & 55.4 & \gain{5.2}  & 9.7  & 47.1 & \textbf{50.6} & \loss{3.5} \\
3   & 6.5  & \textbf{55.3} & 53.9 & \gain{1.4}  & 3.1  & 43.9 & 43.9 & 0.0         & \few{0.5} & \few{25.0} & \few{\textbf{50.0}} & \few{$-$25.0} \\
\midrule
All & 100  & \textbf{72.7} & 72.0 & \gain{0.7}  & 100  & \textbf{63.8} & 62.3 & \gain{1.5}  & 100  & \textbf{68.4} & 67.5 & \gain{0.9} \\
\bottomrule
\end{tabular}
\end{adjustbox}
\end{table}

\section{Extended Inference Cost Analysis}
\label{app:cost}

\begin{figure}[h]
\centering
\includegraphics[width=\linewidth]{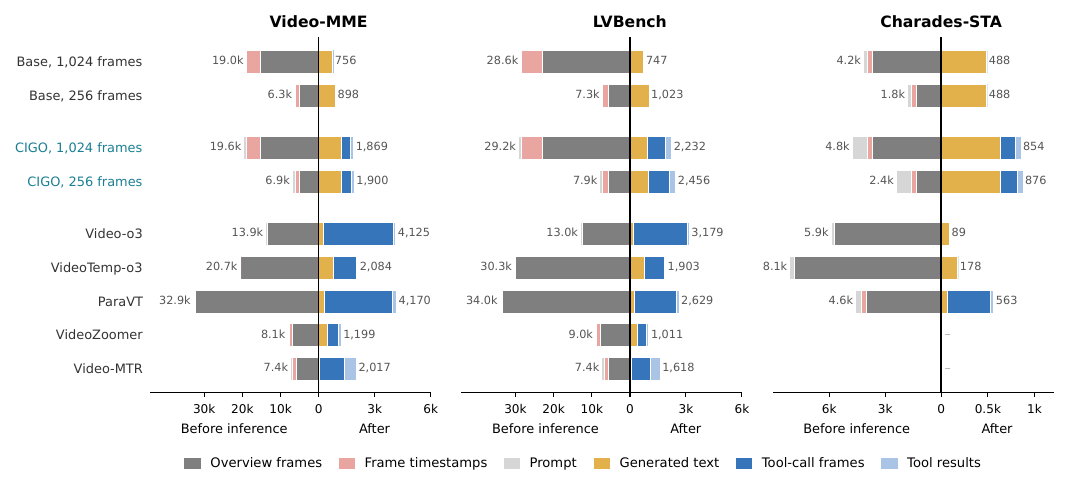}
\caption{\textbf{Tokens per question by source.} Left: tokens available before inference (overview frames, frame timestamps, prompt). Right: tokens added during inference (generated text, tool-call frames, tool results). Numbers indicate the total token count for inputs and generated outputs.}
\label{fig:token-breakdown}
\end{figure}

\Cref{fig:token-breakdown} presents each agent's token usage by source. Overview frames account for most of the input tokens for every agent.  Reducing the maximum number of overview frames from 1,024 to 256  reduces CIGO's input token count by 2.8--3.7$\times$ (19.6k to 6.9k on Video-MME, 29.2k to 7.9k on LVBench). During inference on these two benchmarks, \ours uses fewer tokens for retrieved frames than  Video-o3 and ParaVT.

\section{Qualitative Examples}
\label{app:qualitative}

We conduct qualitative case studies to investigate how the reasoning and tool-call behaviors of \ours differ from those of existing agents. We compare \ours with Video-o3 for multiple-choice questions and VideoTemp-o3 for temporal grounding. Along with the agent trajectories, we report the agent's accuracy over four rollouts for each multiple-choice question. For temporal grounding, we report the IoU between the predicted and ground-truth intervals. To study tool use under the same initial information, we follow the setting in~\Cref{subsec:in-depth-analysis}, where all agents receive an overview of up to 256 initial frames and each keeps the tool-call budget from its original paper.

\paragraph{When to look.}

\begin{figure}[p]
\centering
\begin{qexample}
\qhead{WHEN TO LOOK \textperiodcentered{} ADAPTIVE STOPPING}{The overview already contains the evidence, so CIGO answers without a call}
{\qB\textbf{Q:} What is the installation process after installing the tires?}\par\vspace{1pt}
{\qB \textcolor{qOk}{\bfseries A.~Add various fluids to the car, including engine oil and gasoline}\par B.~Install other casings on the car\par C.~Test drive\par D.~Power up the car\par}
\vspace{1.5pt}{\qS\color{qMuted}LVBench, 49-min video}\par
\vspace{3pt}\qlegend{Video-o3}\par\vspace{1pt}
\begin{tikzpicture}[x=1cm,y=1cm,font=\sffamily\qS]
\fill[qEv!28] (8.083,-0.630) rectangle (8.258,0.230);
\node[anchor=south,text=qEv!70!black,font=\sffamily\qS\bfseries,inner sep=1pt] at (8.170,0.210) {evidence 35:00--36:00};
\node[anchor=south west,text=qMuted,inner sep=1pt] at (10.800,0.210) {answer, correct rollouts};
\node[anchor=east,inner sep=1pt,text=qOurs,font=\sffamily\qB\bfseries] at (1.850,0.000) {CIGO};
\fill[qRail] (1.950,-0.045) rectangle (10.550,0.045);
\node[anchor=west,inner sep=1pt,text=qMuted,font=\sffamily\qS\itshape] at (1.990,0.000) {no call};
\node[anchor=west,inner sep=0pt] at (10.800,0.000) {\qans{qOk}{A}{\cmark}\,{\qS\color{qMuted} 4/4}};
\node[anchor=east,inner sep=1pt,text=qBase,font=\sffamily\qB] at (1.850,-0.420) {Video-o3};
\fill[qRail] (1.950,-0.465) rectangle (10.550,-0.375);
\fill[qBase] (2.315,-0.520) rectangle (2.385,-0.320);
\node[anchor=west,inner sep=1pt,text=qBase!85!black] at (2.425,-0.420) {2:05--2:09};
\node[anchor=west,inner sep=0pt] at (10.800,-0.420) {\qans{qOk}{A}{\cmark}\,{\qS\color{qMuted} 4/4}};
\draw[qMuted!70,line width=0.35pt] (1.950,-0.710) -- (10.550,-0.710);
\draw[qMuted!70,line width=0.35pt] (1.950,-0.710) -- (1.950,-0.760) node[anchor=north,text=qMuted,inner sep=1pt] {0};
\draw[qMuted!70,line width=0.35pt] (3.702,-0.710) -- (3.702,-0.760) node[anchor=north,text=qMuted,inner sep=1pt] {10\,min};
\draw[qMuted!70,line width=0.35pt] (5.454,-0.710) -- (5.454,-0.760) node[anchor=north,text=qMuted,inner sep=1pt] {20\,min};
\draw[qMuted!70,line width=0.35pt] (7.206,-0.710) -- (7.206,-0.760) node[anchor=north,text=qMuted,inner sep=1pt] {30\,min};
\draw[qMuted!70,line width=0.35pt] (8.959,-0.710) -- (8.959,-0.760) node[anchor=north,text=qMuted,inner sep=1pt] {40\,min};
\draw[qMuted!70,line width=0.35pt] (10.550,-0.710) -- (10.550,-0.760) node[anchor=north west,text=qMuted,inner sep=1pt] {49:05};
\end{tikzpicture}
\par\vspace{3pt}
\begin{qcigo}
\qstep{1}{{\color{qText}``I see a frame at approximately 2097.0 seconds showing a person working on a tire [\ldots] \qhl{This sequence strongly suggests that after tire installation, the next step is adding fluids to the car.}''}}{\qoverview{overview frames (4 of 256, one every 11.5\,s)}\par\vspace{2.5pt}\qfr{\qF}{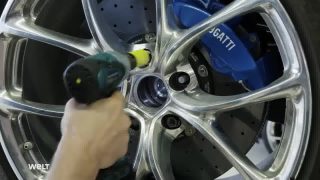}{34:50}{0}\hspace{\qgap}\qfr{\qF}{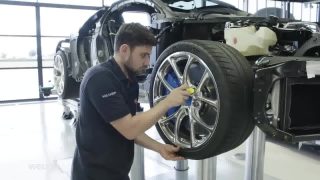}{35:02}{1}\hspace{\qgap}\qfr{\qF}{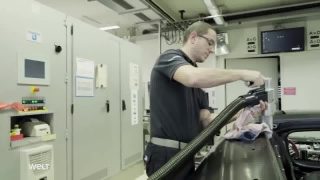}{35:25}{1}\hspace{\qgap}\qfr{\qF}{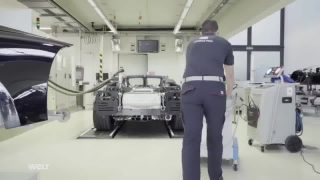}{35:36}{1}\par\vspace{4pt}\qstopchip\hspace{4pt}\qfinal{\qans{qOk}{A}{\cmark}\hspace{4pt}{\qS\color{qMuted}4/4 rollouts correct, no call in any rollout}}}{0}
\end{qcigo}
\par\vspace{3pt}
\begin{qbase}{Video-o3}
\qbstep{1}{{\color{qText}``I need to locate the sequence in the video where tires are installed and then observe the subsequent steps. [\ldots] \qerr{The clue suggests that after tires are installed, various fluids are added}, which is a key part of the post-tire installation process.''}}{\qlookbad{1}{2:05--2:09}{10 frames returned}\par\vspace{1.5pt}{\qS\color{qBad}\bfseries answer already stated before the call}\par\vspace{2.5pt}\qfr{\qF}{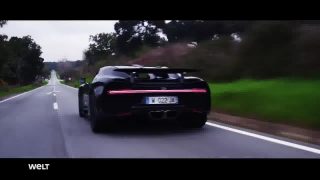}{2:06}{0}\hspace{\qgap}\qfr{\qF}{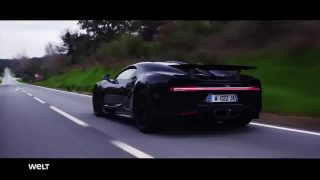}{2:07}{0}\hspace{\qgap}\qfr{\qF}{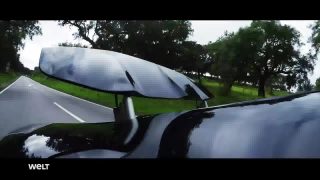}{2:08}{0}\hspace{\qgap}\qfr{\qF}{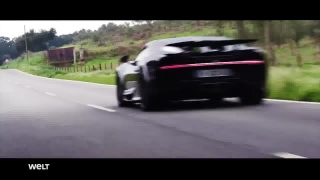}{2:09}{0}}{1}
\qbstepw{2}{{\color{qText}``\qerr{The video shows the installation of tires on the car, followed by scenes where various fluids, including engine oil and gasoline, are being poured into the car through different ports.}''}\par\vspace{3pt}\qstopb\hspace{4pt}\qfinal{\qans{qOk}{A}{\cmark}\hspace{4pt}{\qS\color{qMuted}4/4 rollouts correct, 1 call in all}}}{0}
\end{qbase}
\end{qexample}
\caption{\textbf{Adaptive stopping.} This example shows CIGO answering directly when the overview already contains the evidence. Its overview frames show the wheels being mounted and the car being refueled, and CIGO cites them without calling the tool. Video-o3 suggests the same answer before calling the tool, but then describes tires and fluids that are absent from the retrieved clip, which shows the car on the road.}
\label{fig:qual-stop}
\end{figure}

\begin{figure}[p]
\centering
\begin{qexample}
\qhead{WHEN TO LOOK \textperiodcentered{} VERIFICATION AND SELF-CORRECTION}{A first window that misses the evidence, then a second that finds it}
{\qB\textbf{Q:} How does the vloggers leave the platform and go upstairs?}\par\vspace{1pt}{\qB\color{qMuted}After they get off the high-speed train, they \ldots}\par
{\qB A.~go pass the ticket gate, exiting the train station\par B.~take the escalator and go pass the ticket gate, exiting the train station\par C.~take the escalator, go upstairs and go pass the ticket gate, exiting the train station\par \textcolor{qOk}{\bfseries D.~go upstairs and go pass the ticket gate, exiting the train station}\par}
\vspace{1.5pt}{\qS\color{qMuted}LVBench, 39-min video}\par
\vspace{3pt}\qlegend{Video-o3}\par\vspace{1pt}
\begin{tikzpicture}[x=1cm,y=1cm,font=\sffamily\qS]
\fill[qEv!28] (4.396,-0.630) rectangle (4.532,0.230);
\node[anchor=south,text=qEv!70!black,font=\sffamily\qS\bfseries,inner sep=1pt] at (4.464,0.210) {evidence 11:03--11:40};
\node[anchor=south west,text=qMuted,inner sep=1pt] at (10.800,0.210) {answer, correct rollouts};
\node[anchor=east,inner sep=1pt,text=qOurs,font=\sffamily\qB\bfseries] at (1.850,0.000) {CIGO};
\fill[qRail] (1.950,-0.045) rectangle (10.550,0.045);
\fill[qOurs] (3.905,-0.100) rectangle (4.163,0.100);
\fill[qOurs] (4.237,-0.100) rectangle (4.532,0.100);
\node[anchor=west,inner sep=1pt,text=qOurs!85!black] at (4.572,0.000) {2 windows, enlarged below};
\node[anchor=west,inner sep=0pt] at (10.800,0.000) {\qans{qOk}{D}{\cmark}\,{\qS\color{qMuted} 3/4}};
\node[anchor=east,inner sep=1pt,text=qBase,font=\sffamily\qB] at (1.850,-0.420) {Video-o3};
\fill[qRail] (1.950,-0.465) rectangle (10.550,-0.375);
\fill[qBase] (2.075,-0.520) rectangle (2.145,-0.320);
\node[anchor=west,inner sep=1pt,text=qBase!85!black] at (2.185,-0.420) {0:34--0:38};
\node[anchor=west,inner sep=0pt] at (10.800,-0.420) {\qans{qBad}{C}{\xmark}\,{\qS\color{qMuted} 0/4}};
\draw[qMuted!70,line width=0.35pt] (1.950,-0.710) -- (10.550,-0.710);
\draw[qMuted!70,line width=0.35pt] (1.950,-0.710) -- (1.950,-0.760) node[anchor=north,text=qMuted,inner sep=1pt] {0};
\draw[qMuted!70,line width=0.35pt] (4.163,-0.710) -- (4.163,-0.760) node[anchor=north,text=qMuted,inner sep=1pt] {10\,min};
\draw[qMuted!70,line width=0.35pt] (6.377,-0.710) -- (6.377,-0.760) node[anchor=north,text=qMuted,inner sep=1pt] {20\,min};
\draw[qMuted!70,line width=0.35pt] (8.590,-0.710) -- (8.590,-0.760) node[anchor=north,text=qMuted,inner sep=1pt] {30\,min};
\draw[qMuted!70,line width=0.35pt] (10.550,-0.710) -- (10.550,-0.760) node[anchor=north west,text=qMuted,inner sep=1pt] {38:51};
\fill[qOurs!35] (3.831,-0.740) rectangle (4.606,-0.680);
\fill[qOurs!6] (3.831,-0.990) -- (4.606,-0.990) -- (10.550,-1.110) -- (1.950,-1.110) -- cycle;
\fill[qOurs!3] (1.950,-1.110) rectangle (10.550,-1.590);
\fill[qEv!28] (8.216,-1.590) rectangle (9.731,-1.110);
\draw[qMuted!70,line width=0.35pt] (1.950,-1.590) -- (10.550,-1.590);
\node[anchor=east,inner sep=1pt,text=qOurs,font=\sffamily\qB\bfseries] at (1.850,-1.250) {CIGO};
\node[anchor=east,inner sep=1pt,text=qMuted] at (1.850,-1.470) {enlarged};
\fill[qOurs] (2.769,-1.300) rectangle (5.636,-1.180);
\node[qnumtl,minimum size=7.5pt,font=\sffamily\fontsize{5}{6}\selectfont\bfseries] at (2.629,-1.240) {1};
\node[anchor=west,inner sep=1pt,text=qOurs!85!black] at (10.800,-1.240) {\textbf{1}\, 8:50--10:00 \textperiodcentered{} 70\,s \textperiodcentered{} \textit{misses}};
\fill[qOurs] (6.455,-1.530) rectangle (9.731,-1.410);
\node[qnumtl,minimum size=7.5pt,font=\sffamily\fontsize{5}{6}\selectfont\bfseries] at (6.315,-1.470) {2};
\node[anchor=west,inner sep=1pt,text=qOurs!85!black] at (10.800,-1.470) {\textbf{2}\, 10:20--11:40 \textperiodcentered{} 80\,s};
\draw[qMuted!70,line width=0.35pt] (1.950,-1.590) -- (1.950,-1.640) node[anchor=north,text=qMuted,inner sep=1pt] {8:30};
\draw[qMuted!70,line width=0.35pt] (3.179,-1.590) -- (3.179,-1.640) node[anchor=north,text=qMuted,inner sep=1pt] {9:00};
\draw[qMuted!70,line width=0.35pt] (4.407,-1.590) -- (4.407,-1.640) node[anchor=north,text=qMuted,inner sep=1pt] {9:30};
\draw[qMuted!70,line width=0.35pt] (5.636,-1.590) -- (5.636,-1.640) node[anchor=north,text=qMuted,inner sep=1pt] {10:00};
\draw[qMuted!70,line width=0.35pt] (6.864,-1.590) -- (6.864,-1.640) node[anchor=north,text=qMuted,inner sep=1pt] {10:30};
\draw[qMuted!70,line width=0.35pt] (8.093,-1.590) -- (8.093,-1.640) node[anchor=north,text=qMuted,inner sep=1pt] {11:00};
\draw[qMuted!70,line width=0.35pt] (9.321,-1.590) -- (9.321,-1.640) node[anchor=north,text=qMuted,inner sep=1pt] {11:30};
\draw[qMuted!70,line width=0.35pt] (10.550,-1.590) -- (10.550,-1.640) node[anchor=north,text=qMuted,inner sep=1pt] {12:00};
\end{tikzpicture}
\par\vspace{3pt}
\begin{qcigo}
\qstep{1}{{\color{qText}``\qhl{However, I'm not completely certain.} I think the most accurate answer would be option C''}}{\qlook{1}{8:50--10:00}{64 frames returned}\par\vspace{2.5pt}\qfr{\qF}{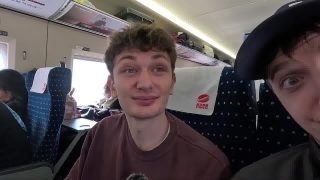}{8:58}{0}\hspace{\qgap}\qfr{\qF}{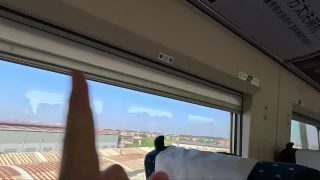}{9:18}{0}\hspace{\qgap}\qfr{\qF}{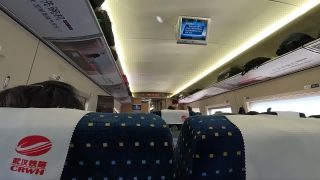}{9:34}{0}\hspace{\qgap}\qfr{\qF}{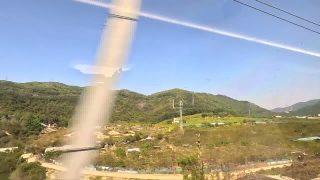}{9:54}{0}}{1}
\qstep{2}{{\color{qText}``This sequence shows the vloggers inside the high-speed train, then looking out the window at the landscape [\ldots] \qhl{I'm still not seeing specific information about stairs or escalators.}''}}{\qlook{2}{10:20--11:40}{64 frames returned}\par\vspace{2.5pt}\qfr{\qF}{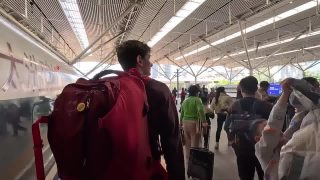}{10:28}{0}\hspace{\qgap}\qfr{\qF}{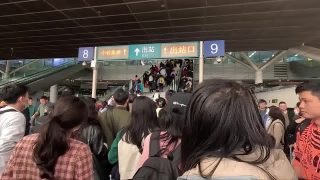}{10:44}{0}\hspace{\qgap}\qfr{\qF}{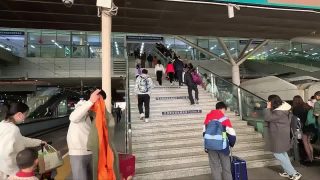}{11:04}{1}\hspace{\qgap}\qfr{\qF}{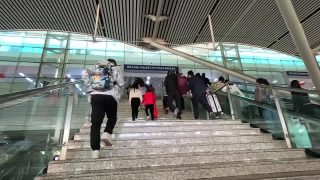}{11:16}{1}}{1}
\qstepw{3}{{\color{qText}``They walk up the stairs (665.0s-697.5s) [\ldots] \qhl{There's no mention of an escalator in the frames - they're using stairs, not an escalator.}''}\par\vspace{3pt}\qstopchip\hspace{4pt}\qfinal{\qans{qOk}{D}{\cmark}\hspace{4pt}{\qS\color{qMuted}3/4 rollouts correct, 1--3 calls}}}{0}
\end{qcigo}
\par\vspace{3pt}
\begin{qbase}{Video-o3}
\qbstep{1}{{\color{qText}``I will look for visual cues showing them walking, using stairs or escalators, and passing through gates or exits.''}}{\qlookb{1}{0:34--0:38}{10 frames returned}\par\vspace{2.5pt}\qfr{\qF}{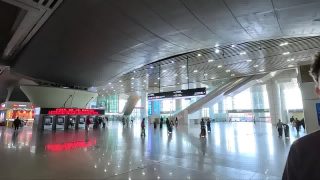}{0:35}{0}\hspace{\qgap}\qfr{\qF}{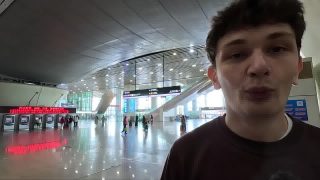}{0:36}{0}\hspace{\qgap}\qfr{\qF}{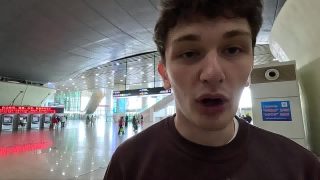}{0:37}{0}\hspace{\qgap}\qfr{\qF}{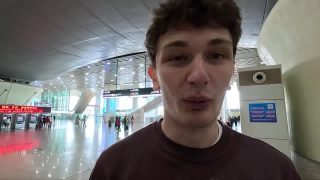}{0:38}{0}}{1}
\qbstepw{2}{{\color{qText}``The video shows the vloggers getting off the high-speed train and then \qerr{walking towards an escalator. They ascend the escalator}, go upstairs, and proceed to pass through the ticket gate, exiting the train station.''}\par\vspace{3pt}\qstopb\hspace{4pt}\qfinal{\qans{qBad}{C}{\xmark}\hspace{4pt}{\qS\color{qMuted}0/4 rollouts correct, 1 call in all}}}{0}
\end{qbase}
\end{qexample}
\caption{\textbf{Verification and self-correction.} CIGO is initially uncertain about whether the vloggers take the stairs or an escalator. CIGO retrieves a clip that misses the relevant event and then retrieves a second clip, identifies the stairs, and revises its answer from C to D. Video-o3 makes a single call and describes an escalator that is absent from its retrieved clip.}
\label{fig:qual-correct}
\end{figure}
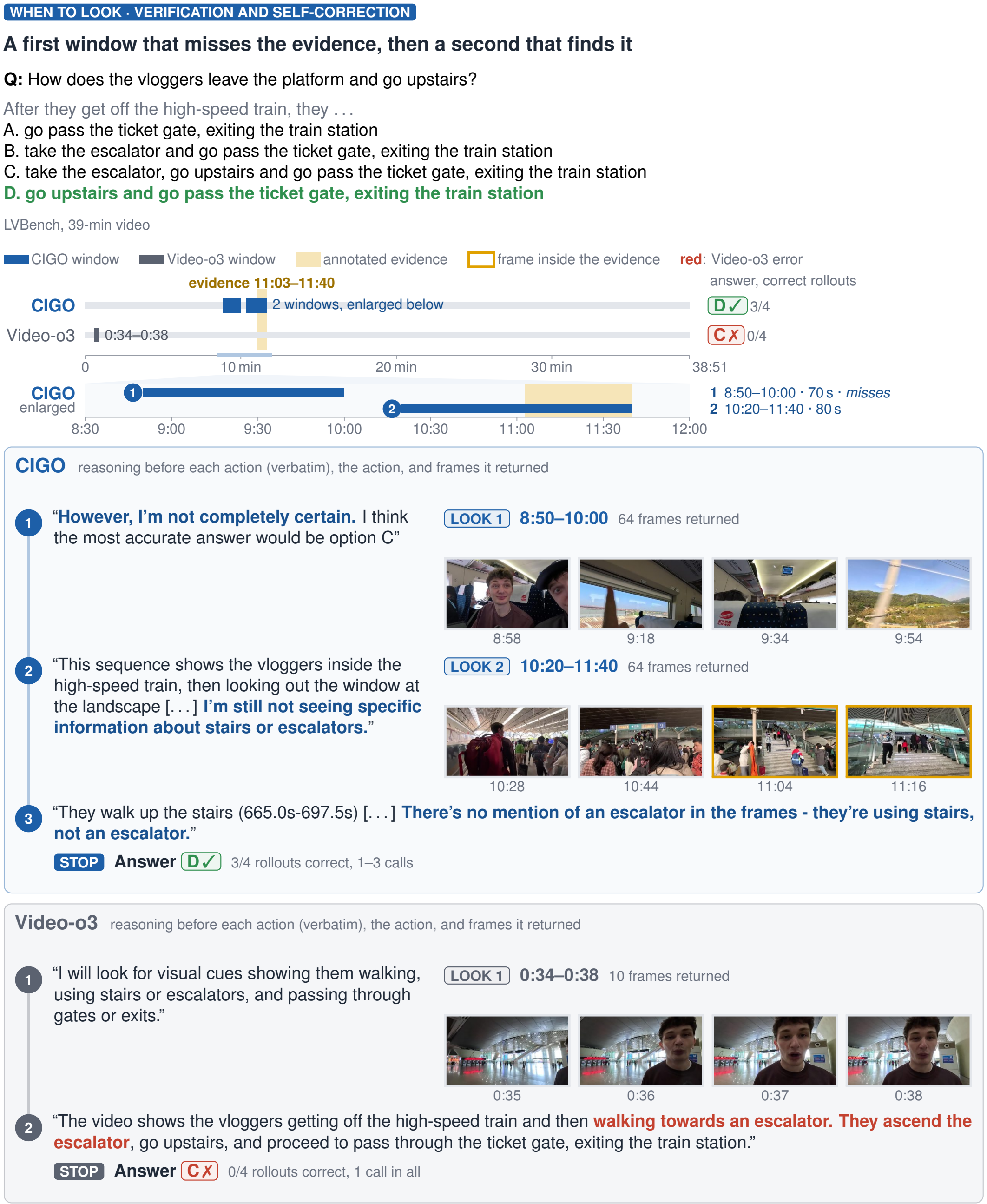

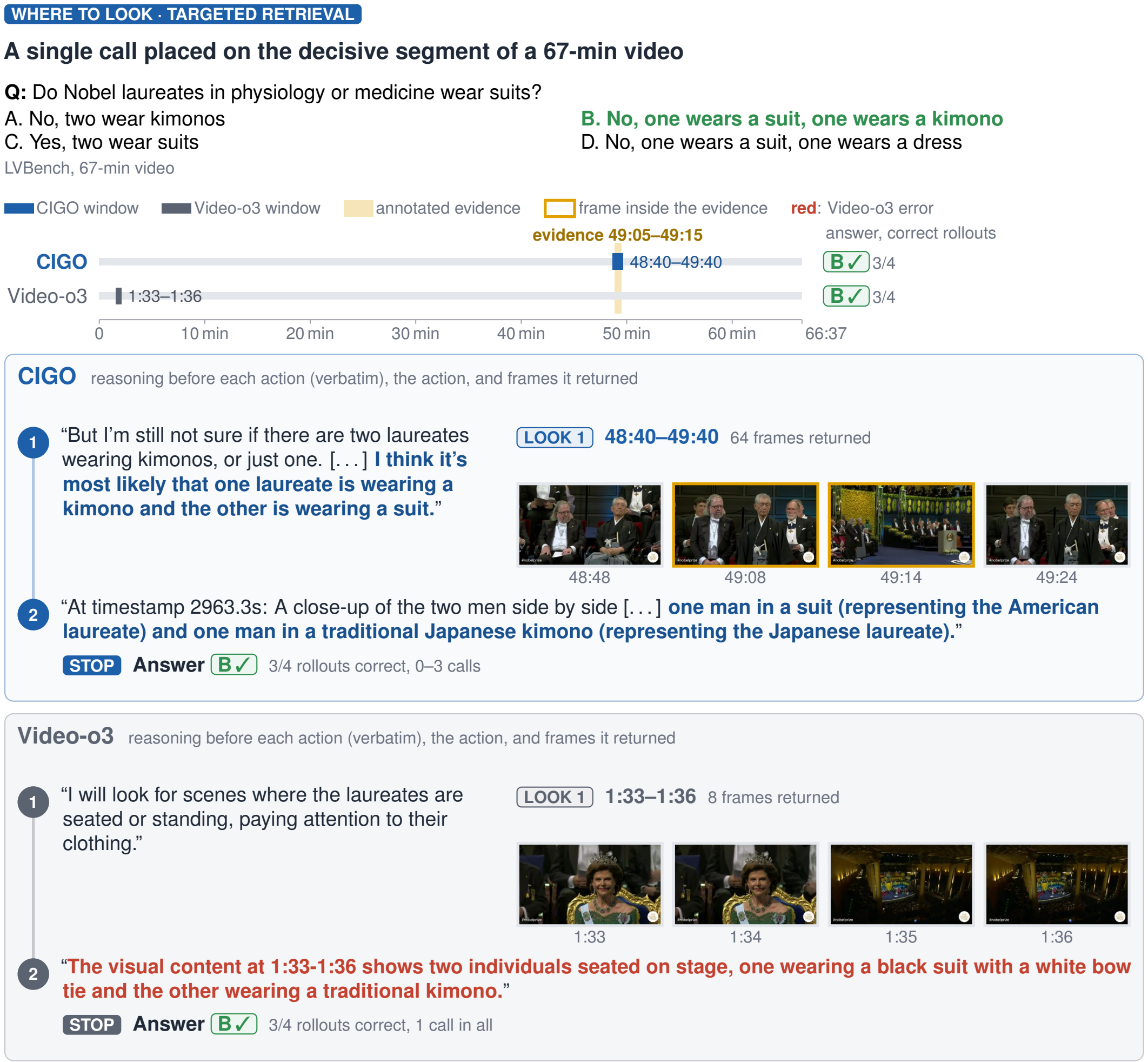
\begin{figure}[p]
\centering
\begin{qexample}
\qhead{WHERE TO LOOK \textperiodcentered{} TARGETED RETRIEVAL}{A single call placed on the decisive segment of a 67-min video}
{\qB\textbf{Q:} Do Nobel laureates in physiology or medicine wear suits?}\par\vspace{1pt}
{\qB\renewcommand{\arraystretch}{0.95}\begin{tabular}{@{}p{0.495\linewidth}@{\hspace{0.01\linewidth}}p{0.495\linewidth}@{}}A.~No, two wear kimonos & \textcolor{qOk}{\bfseries B.~No, one wears a suit, one wears a kimono}\\ C.~Yes, two wear suits & D.~No, one wears a suit, one wears a dress\end{tabular}}\par
\vspace{1.5pt}{\qS\color{qMuted}LVBench, 67-min video}\par
\vspace{3pt}\qlegend{Video-o3}\par\vspace{1pt}
\begin{tikzpicture}[x=1cm,y=1cm,font=\sffamily\qS]
\fill[qEv!28] (8.257,-0.630) rectangle (8.337,0.230);
\node[anchor=south,text=qEv!70!black,font=\sffamily\qS\bfseries,inner sep=1pt] at (8.297,0.210) {evidence 49:05--49:15};
\node[anchor=south west,text=qMuted,inner sep=1pt] at (10.800,0.210) {answer, correct rollouts};
\node[anchor=east,inner sep=1pt,text=qOurs,font=\sffamily\qB\bfseries] at (1.850,0.000) {CIGO};
\fill[qRail] (1.950,-0.045) rectangle (10.550,0.045);
\fill[qOurs] (8.233,-0.100) rectangle (8.362,0.100);
\node[anchor=west,inner sep=1pt,text=qOurs!85!black] at (8.402,0.000) {48:40--49:40};
\node[anchor=west,inner sep=0pt] at (10.800,0.000) {\qans{qOk}{B}{\cmark}\,{\qS\color{qMuted} 3/4}};
\node[anchor=east,inner sep=1pt,text=qBase,font=\sffamily\qB] at (1.850,-0.420) {Video-o3};
\fill[qRail] (1.950,-0.465) rectangle (10.550,-0.375);
\fill[qBase] (2.150,-0.520) rectangle (2.220,-0.320);
\node[anchor=west,inner sep=1pt,text=qBase!85!black] at (2.260,-0.420) {1:33--1:36};
\node[anchor=west,inner sep=0pt] at (10.800,-0.420) {\qans{qOk}{B}{\cmark}\,{\qS\color{qMuted} 3/4}};
\draw[qMuted!70,line width=0.35pt] (1.950,-0.710) -- (10.550,-0.710);
\draw[qMuted!70,line width=0.35pt] (1.950,-0.710) -- (1.950,-0.760) node[anchor=north,text=qMuted,inner sep=1pt] {0};
\draw[qMuted!70,line width=0.35pt] (3.241,-0.710) -- (3.241,-0.760) node[anchor=north,text=qMuted,inner sep=1pt] {10\,min};
\draw[qMuted!70,line width=0.35pt] (4.532,-0.710) -- (4.532,-0.760) node[anchor=north,text=qMuted,inner sep=1pt] {20\,min};
\draw[qMuted!70,line width=0.35pt] (5.823,-0.710) -- (5.823,-0.760) node[anchor=north,text=qMuted,inner sep=1pt] {30\,min};
\draw[qMuted!70,line width=0.35pt] (7.114,-0.710) -- (7.114,-0.760) node[anchor=north,text=qMuted,inner sep=1pt] {40\,min};
\draw[qMuted!70,line width=0.35pt] (8.405,-0.710) -- (8.405,-0.760) node[anchor=north,text=qMuted,inner sep=1pt] {50\,min};
\draw[qMuted!70,line width=0.35pt] (9.696,-0.710) -- (9.696,-0.760) node[anchor=north,text=qMuted,inner sep=1pt] {60\,min};
\draw[qMuted!70,line width=0.35pt] (10.550,-0.710) -- (10.550,-0.760) node[anchor=north west,text=qMuted,inner sep=1pt] {66:37};
\end{tikzpicture}
\par\vspace{3pt}
\begin{qcigo}
\qstep{1}{{\color{qText}``But I'm still not sure if there are two laureates wearing kimonos, or just one. [\ldots] \qhl{I think it's most likely that one laureate is wearing a kimono and the other is wearing a suit.}''}}{\qlook{1}{48:40--49:40}{64 frames returned}\par\vspace{2.5pt}\qfr{\qF}{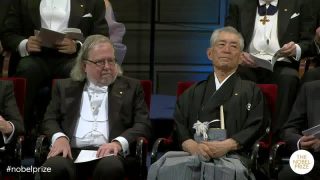}{48:48}{0}\hspace{\qgap}\qfr{\qF}{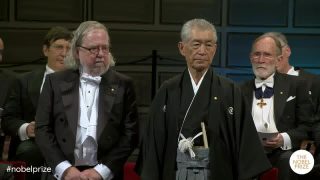}{49:08}{1}\hspace{\qgap}\qfr{\qF}{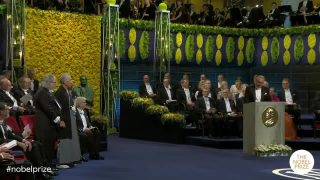}{49:14}{1}\hspace{\qgap}\qfr{\qF}{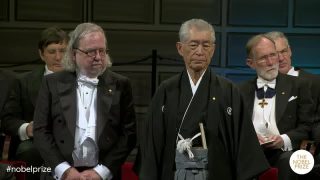}{49:24}{0}}{1}
\qstepw{2}{{\color{qText}``At timestamp 2963.3s: A close-up of the two men side by side [\ldots] \qhl{one man in a suit (representing the American laureate) and one man in a traditional Japanese kimono (representing the Japanese laureate).}''}\par\vspace{3pt}\qstopchip\hspace{4pt}\qfinal{\qans{qOk}{B}{\cmark}\hspace{4pt}{\qS\color{qMuted}3/4 rollouts correct, 0--3 calls}}}{0}
\end{qcigo}
\par\vspace{3pt}
\begin{qbase}{Video-o3}
\qbstep{1}{{\color{qText}``I will look for scenes where the laureates are seated or standing, paying attention to their clothing.''}}{\qlookb{1}{1:33--1:36}{8 frames returned}\par\vspace{2.5pt}\qfr{\qF}{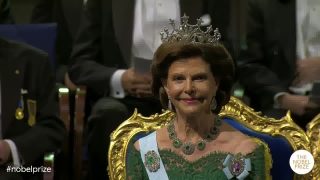}{1:33}{0}\hspace{\qgap}\qfr{\qF}{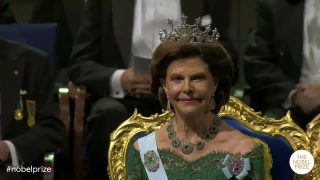}{1:34}{0}\hspace{\qgap}\qfr{\qF}{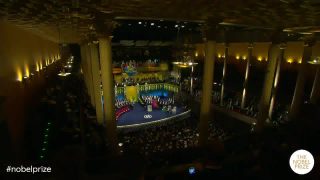}{1:35}{0}\hspace{\qgap}\qfr{\qF}{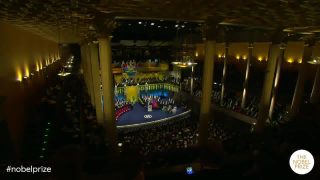}{1:36}{0}}{1}
\qbstepw{2}{{\color{qText}``\qerr{The visual content at 1:33-1:36 shows two individuals seated on stage, one wearing a black suit with a white bow tie and the other wearing a traditional kimono.}''}\par\vspace{3pt}\qstopb\hspace{4pt}\qfinal{\qans{qOk}{B}{\cmark}\hspace{4pt}{\qS\color{qMuted}3/4 rollouts correct, 1 call in all}}}{0}
\end{qbase}
\end{qexample}
\caption{\textbf{Targeted retrieval.} This example shows a single, well-placed call. From the overview, CIGO forms a hypothesis about the laureates' clothing and spends one call on the award segment, 49\,min into the video, whose frames confirm it. Video-o3 retrieves a 3-s clip of the ceremony's opening and attributes the laureates' clothing to it.}
\label{fig:qual-targeted}
\end{figure}

\begin{figure}[p]
\centering
\begin{qexample}
\qhead{WHERE TO LOOK \textperiodcentered{} COARSE-TO-FINE SEARCH}{A broad first window followed by narrower ones}
{\qB\textbf{Q:} Are there foxes in the place that has a cage with rabbits?}\par\vspace{1pt}
{\qB\begin{tabular}{@{}p{0.25\linewidth}@{}p{0.25\linewidth}@{}p{0.25\linewidth}@{}p{0.25\linewidth}@{}}A.~Hard to observe & B.~No & \textcolor{qOk}{\bfseries C.~Yes} & D.~I don't know\end{tabular}}\par
\vspace{1.5pt}{\qS\color{qMuted}LVBench, 71-min video}\par
\vspace{3pt}\qlegend{Video-o3}\par\vspace{1pt}
\begin{tikzpicture}[x=1cm,y=1cm,font=\sffamily\qS]
\fill[qEv!28] (7.161,-0.630) rectangle (7.241,0.230);
\node[anchor=south,text=qEv!70!black,font=\sffamily\qS\bfseries,inner sep=1pt] at (7.201,0.210) {evidence 43:00--43:22};
\node[anchor=south west,text=qMuted,inner sep=1pt] at (10.800,0.210) {answer, correct rollouts};
\node[anchor=east,inner sep=1pt,text=qOurs,font=\sffamily\qB\bfseries] at (1.850,0.000) {CIGO};
\fill[qRail] (1.950,-0.045) rectangle (10.550,0.045);
\fill[qOurs] (7.073,-0.100) rectangle (7.402,0.100);
\fill[qOurs] (7.275,-0.100) rectangle (7.467,0.100);
\fill[qOurs] (7.211,-0.100) rectangle (7.321,0.100);
\node[anchor=west,inner sep=1pt,text=qOurs!85!black] at (7.507,0.000) {3 windows, enlarged below};
\node[anchor=west,inner sep=0pt] at (10.800,0.000) {\qans{qOk}{C}{\cmark}\,{\qS\color{qMuted} 4/4}};
\node[anchor=east,inner sep=1pt,text=qBase,font=\sffamily\qB] at (1.850,-0.420) {Video-o3};
\fill[qRail] (1.950,-0.465) rectangle (10.550,-0.375);
\fill[qBase] (2.112,-0.520) rectangle (2.182,-0.320);
\node[anchor=west,inner sep=1pt,text=qBase!85!black] at (2.222,-0.420) {1:20--1:25};
\node[anchor=west,inner sep=0pt] at (10.800,-0.420) {\qans{qOk}{C}{\cmark}\,{\qS\color{qMuted} 4/4}};
\draw[qMuted!70,line width=0.35pt] (1.950,-0.710) -- (10.550,-0.710);
\draw[qMuted!70,line width=0.35pt] (1.950,-0.710) -- (1.950,-0.760) node[anchor=north,text=qMuted,inner sep=1pt] {0};
\draw[qMuted!70,line width=0.35pt] (3.166,-0.710) -- (3.166,-0.760) node[anchor=north,text=qMuted,inner sep=1pt] {10\,min};
\draw[qMuted!70,line width=0.35pt] (4.382,-0.710) -- (4.382,-0.760) node[anchor=north,text=qMuted,inner sep=1pt] {20\,min};
\draw[qMuted!70,line width=0.35pt] (5.598,-0.710) -- (5.598,-0.760) node[anchor=north,text=qMuted,inner sep=1pt] {30\,min};
\draw[qMuted!70,line width=0.35pt] (6.814,-0.710) -- (6.814,-0.760) node[anchor=north,text=qMuted,inner sep=1pt] {40\,min};
\draw[qMuted!70,line width=0.35pt] (8.030,-0.710) -- (8.030,-0.760) node[anchor=north,text=qMuted,inner sep=1pt] {50\,min};
\draw[qMuted!70,line width=0.35pt] (9.247,-0.710) -- (9.247,-0.760) node[anchor=north,text=qMuted,inner sep=1pt] {60\,min};
\draw[qMuted!70,line width=0.35pt] (10.550,-0.710) -- (10.550,-0.760) node[anchor=north west,text=qMuted,inner sep=1pt] {70:43};
\fill[qOurs!35] (7.027,-0.740) rectangle (7.514,-0.680);
\fill[qOurs!6] (7.027,-0.990) -- (7.514,-0.990) -- (10.550,-1.110) -- (1.950,-1.110) -- cycle;
\fill[qOurs!3] (1.950,-1.110) rectangle (10.550,-1.820);
\fill[qEv!28] (4.638,-1.820) rectangle (5.426,-1.110);
\draw[qMuted!70,line width=0.35pt] (1.950,-1.820) -- (10.550,-1.820);
\node[anchor=east,inner sep=1pt,text=qOurs,font=\sffamily\qB\bfseries] at (1.850,-1.365) {CIGO};
\node[anchor=east,inner sep=1pt,text=qMuted] at (1.850,-1.585) {enlarged};
\fill[qOurs] (2.758,-1.300) rectangle (8.578,-1.180);
\node[qnumtl,minimum size=7.5pt,font=\sffamily\fontsize{5}{6}\selectfont\bfseries] at (2.618,-1.240) {1};
\node[anchor=west,inner sep=1pt,text=qOurs!85!black] at (10.800,-1.240) {\textbf{1}\, 42:08--44:50 \textperiodcentered{} 162\,s};
\fill[qOurs] (6.335,-1.530) rectangle (9.729,-1.410);
\node[qnumtl,minimum size=7.5pt,font=\sffamily\fontsize{5}{6}\selectfont\bfseries] at (6.195,-1.470) {2};
\node[anchor=west,inner sep=1pt,text=qOurs!85!black] at (10.800,-1.470) {\textbf{2}\, 43:47--45:22 \textperiodcentered{} 95\,s \textperiodcentered{} \textit{misses}};
\fill[qOurs] (5.207,-1.760) rectangle (7.150,-1.640);
\node[qnumtl,minimum size=7.5pt,font=\sffamily\fontsize{5}{6}\selectfont\bfseries] at (5.067,-1.700) {3};
\node[anchor=west,inner sep=1pt,text=qOurs!85!black] at (10.800,-1.700) {\textbf{3}\, 43:16--44:10 \textperiodcentered{} 54\,s};
\draw[qMuted!70,line width=0.35pt] (2.487,-1.820) -- (2.487,-1.870) node[anchor=north,text=qMuted,inner sep=1pt] {42:00};
\draw[qMuted!70,line width=0.35pt] (4.638,-1.820) -- (4.638,-1.870) node[anchor=north,text=qMuted,inner sep=1pt] {43:00};
\draw[qMuted!70,line width=0.35pt] (6.788,-1.820) -- (6.788,-1.870) node[anchor=north,text=qMuted,inner sep=1pt] {44:00};
\draw[qMuted!70,line width=0.35pt] (8.938,-1.820) -- (8.938,-1.870) node[anchor=north,text=qMuted,inner sep=1pt] {45:00};
\end{tikzpicture}
\par\vspace{3pt}
\begin{qcigo}
\qstep{1}{{\color{qText}``\qhl{I think the safest answer is A. Hard to observe}, since the video description doesn't provide clear information about foxes in the cage scene location.''}}{\qlook{1}{42:08--44:50}{64 frames returned}\par\vspace{2.5pt}\qfr{\qF}{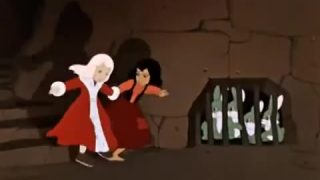}{42:43}{0}\hspace{\qgap}\qfr{\qF}{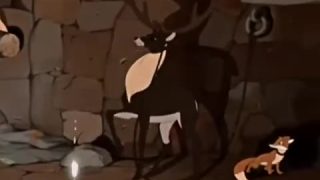}{42:48}{0}\hspace{\qgap}\qfr{\qF}{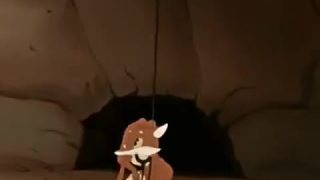}{43:20}{1}\hspace{\qgap}\qfr{\qF}{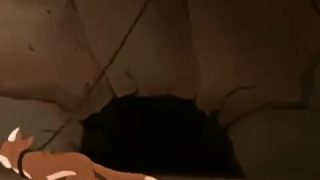}{43:22}{1}}{1}
\qstep{2}{{\color{qText}``the fact that multiple foxes appear in the same time frame as the cage scene suggests that they might be in the same location. [\ldots] \qhl{the most reasonable answer would be ``C. Yes''}''}}{\qlook{2}{43:47--45:22}{64 frames returned}\par\vspace{2.5pt}\qfr{\qF}{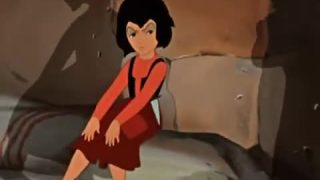}{43:51}{0}\hspace{\qgap}\qfr{\qF}{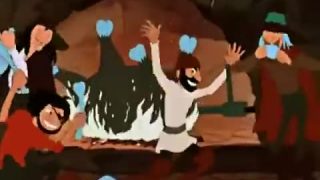}{44:19}{0}\hspace{\qgap}\qfr{\qF}{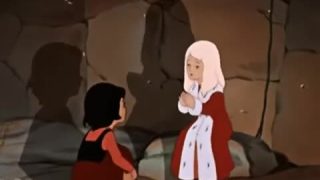}{44:39}{0}\hspace{\qgap}\qfr{\qF}{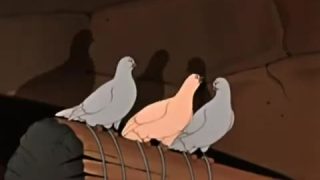}{45:11}{0}}{1}
\qstep{3}{{\color{qText}``\qhl{without explicit visual evidence of foxes being near the cage with rabbits, I'm not confident in saying ``Yes''.}''}}{\qlook{3}{43:16--44:10}{64 frames returned}\par\vspace{2.5pt}\qfr{\qF}{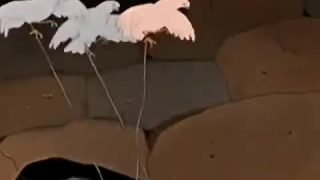}{43:18}{1}\hspace{\qgap}\qfr{\qF}{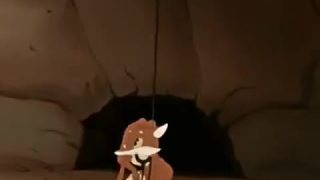}{43:20}{1}\hspace{\qgap}\qfr{\qF}{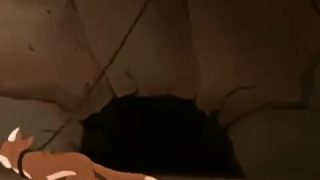}{43:22}{1}\hspace{\qgap}\qfr{\qF}{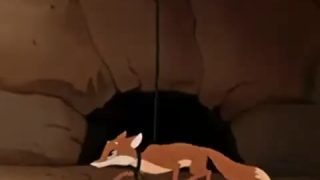}{43:30}{0}}{1}
\qstepw{4}{{\color{qText}``These frames consistently show that the fox is in the same location as the cage with rabbits. [\ldots] \qhl{Since we've seen the fox in the same scene as the cage with rabbits, the answer is clearly ``Yes''.}''}\par\vspace{3pt}\qstopchip\hspace{4pt}\qfinal{\qans{qOk}{C}{\cmark}\hspace{4pt}{\qS\color{qMuted}4/4 rollouts correct, 0--3 calls}}}{0}
\end{qcigo}
\par\vspace{3pt}
\begin{qbase}{Video-o3}
\qbstep{1}{{\color{qText}``I will scan the video for a setting that includes a cage and observe whether any foxes are present nearby or interacting with the rabbits.''}}{\qlookb{1}{1:20--1:25}{12 frames returned}\par\vspace{2.5pt}\qfr{\qF}{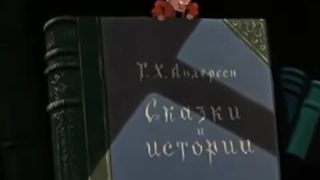}{1:20}{0}\hspace{\qgap}\qfr{\qF}{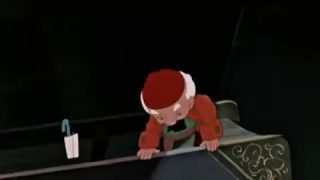}{1:21}{0}\hspace{\qgap}\qfr{\qF}{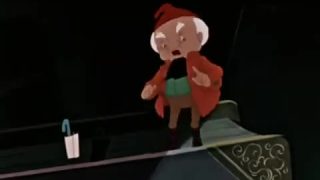}{1:23}{0}\hspace{\qgap}\qfr{\qF}{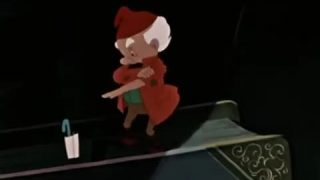}{1:25}{0}}{1}
\qbstepw{2}{{\color{qText}``\qerr{In the frames from 1:20 to 1:25, the video shows a cage with rabbits inside. A fox is clearly visible standing next to the cage}, looking at the rabbits.''}\par\vspace{3pt}\qstopb\hspace{4pt}\qfinal{\qans{qOk}{C}{\cmark}\hspace{4pt}{\qS\color{qMuted}4/4 rollouts correct, 1 call in all}}}{0}
\end{qbase}
\end{qexample}
\caption{\textbf{Coarse-to-fine search (question answering).} CIGO initially considers the question difficult to answer and retrieves a broad temporal window, followed by progressively narrower windows. Its final retrieval shows a fox in the cellar where the rabbits are caged, and CIGO correctly answers \emph{Yes}. Video-o3 retrieves a clip of the opening scene and describes a fox and a cage that the clip does not show.}
\label{fig:qual-search}
\end{figure}
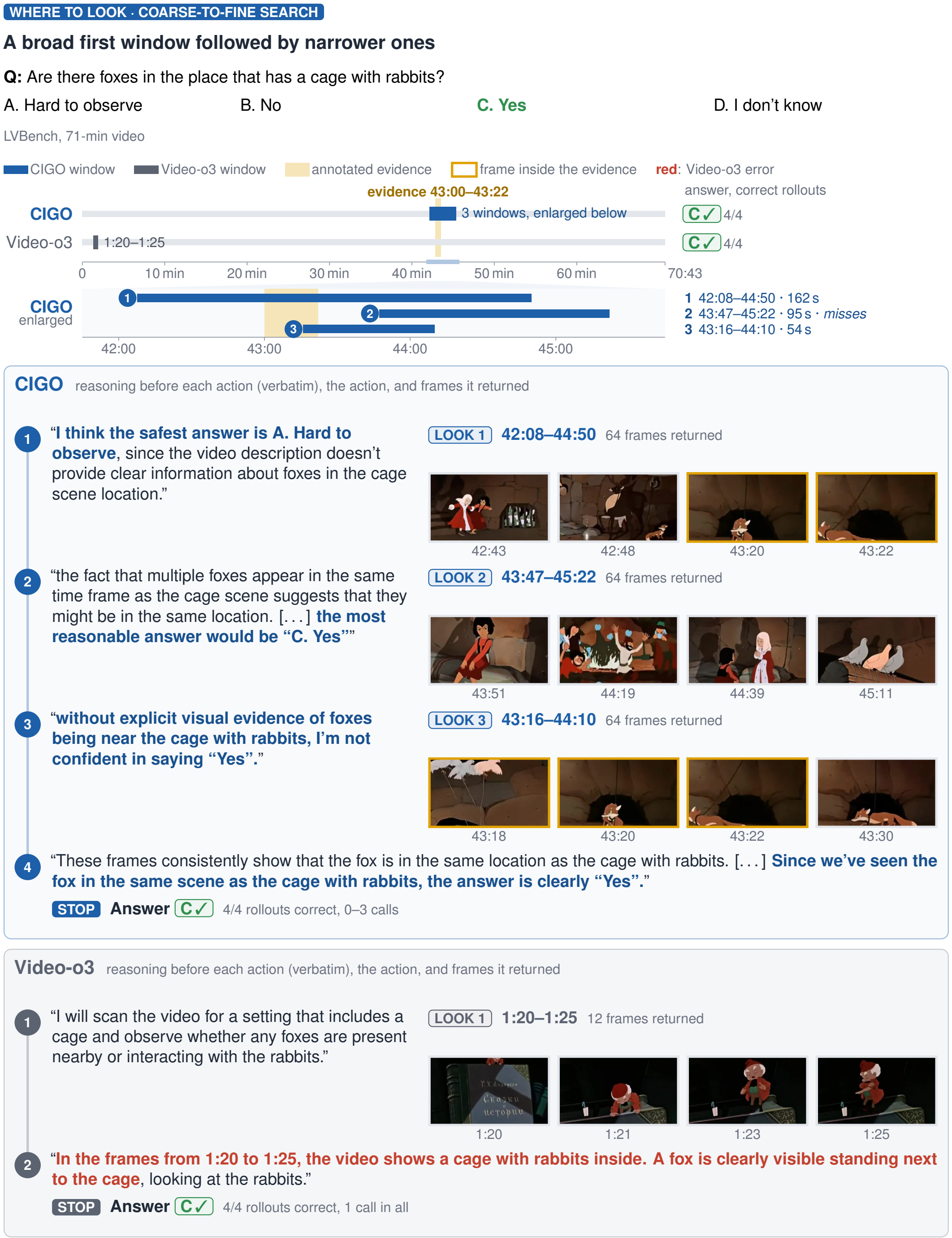

\begin{figure}[p]
\centering
\begin{qexample}
\qhead{WHERE TO LOOK \textperiodcentered{} COARSE-TO-FINE SEARCH}{CIGO progressively narrows its retrieval windows}
{\qB\textbf{Query:} the person takes out their phone.}\par
\vspace{1.5pt}{\qS\color{qMuted}Charades-STA, 48-s video}\par
\vspace{3pt}\qlegend{VideoTemp-o3}\par\vspace{1pt}
\begin{tikzpicture}[x=1cm,y=1cm,font=\sffamily\qS]
\fill[qEv!28] (8.033,-0.630) rectangle (8.928,0.230);
\node[anchor=south,text=qEv!70!black,font=\sffamily\qS\bfseries,inner sep=1pt] at (8.481,0.210) {evidence 34--39\,s};
\node[anchor=south west,text=qMuted,inner sep=1pt] at (10.800,0.210) {final span, IoU};
\node[anchor=east,inner sep=1pt,text=qOurs,font=\sffamily\qB\bfseries] at (1.850,0.000) {CIGO};
\fill[qRail] (1.950,-0.045) rectangle (10.550,0.045);
\fill[qOurs] (7.318,-0.100) rectangle (10.538,0.100);
\fill[qOurs] (6.423,-0.100) rectangle (8.570,0.100);
\fill[qOurs] (7.675,-0.100) rectangle (8.749,0.100);
\node[anchor=east,inner sep=1pt,text=qOurs!85!black] at (6.373,0.000) {3 windows, enlarged below};
\node[anchor=west,inner sep=0pt] at (10.800,0.000) {\qiou{qOk}{34--39.5\,s}{0.91}};
\node[anchor=east,inner sep=1pt,text=qBase,font=\sffamily\qB] at (1.850,-0.420) {VideoTemp-o3};
\fill[qRail] (1.950,-0.465) rectangle (10.550,-0.375);
\node[anchor=west,inner sep=1pt,text=qMuted,font=\sffamily\qS\itshape] at (1.990,-0.420) {no call};
\node[anchor=west,inner sep=0pt] at (10.800,-0.420) {\qiou{qBad}{39--47\,s}{0.00}};
\draw[qMuted!70,line width=0.35pt] (1.950,-0.710) -- (10.550,-0.710);
\draw[qMuted!70,line width=0.35pt] (1.950,-0.710) -- (1.950,-0.760) node[anchor=north,text=qMuted,inner sep=1pt] {0\,s};
\draw[qMuted!70,line width=0.35pt] (3.739,-0.710) -- (3.739,-0.760) node[anchor=north,text=qMuted,inner sep=1pt] {10\,s};
\draw[qMuted!70,line width=0.35pt] (5.528,-0.710) -- (5.528,-0.760) node[anchor=north,text=qMuted,inner sep=1pt] {20\,s};
\draw[qMuted!70,line width=0.35pt] (7.318,-0.710) -- (7.318,-0.760) node[anchor=north,text=qMuted,inner sep=1pt] {30\,s};
\draw[qMuted!70,line width=0.35pt] (9.107,-0.710) -- (9.107,-0.760) node[anchor=north,text=qMuted,inner sep=1pt] {40\,s};
\draw[qMuted!70,line width=0.35pt] (10.550,-0.710) -- (10.550,-0.760) node[anchor=north west,text=qMuted,inner sep=1pt] {48\,s};
\fill[qOurs!35] (5.528,-0.740) rectangle (10.538,-0.680);
\fill[qOurs!6] (5.528,-0.990) -- (10.538,-0.990) -- (10.550,-1.110) -- (1.950,-1.110) -- cycle;
\fill[qOurs!3] (1.950,-1.110) rectangle (10.550,-1.820);
\fill[qEv!28] (6.250,-1.820) rectangle (7.786,-1.110);
\draw[qMuted!70,line width=0.35pt] (1.950,-1.820) -- (10.550,-1.820);
\node[anchor=east,inner sep=1pt,text=qOurs,font=\sffamily\qB\bfseries] at (1.850,-1.365) {CIGO};
\node[anchor=east,inner sep=1pt,text=qMuted] at (1.850,-1.585) {enlarged};
\fill[qOurs] (5.021,-1.300) rectangle (10.550,-1.180);
\node[qnumtl,minimum size=7.5pt,font=\sffamily\fontsize{5}{6}\selectfont\bfseries] at (4.881,-1.240) {1};
\node[anchor=west,inner sep=1pt,text=qOurs!85!black] at (10.800,-1.240) {\textbf{1}\, 30--48\,s \textperiodcentered{} 18\,s};
\fill[qOurs] (3.486,-1.530) rectangle (7.171,-1.410);
\node[qnumtl,minimum size=7.5pt,font=\sffamily\fontsize{5}{6}\selectfont\bfseries] at (3.346,-1.470) {2};
\node[anchor=west,inner sep=1pt,text=qOurs!85!black] at (10.800,-1.470) {\textbf{2}\, 25--37\,s \textperiodcentered{} 12\,s};
\fill[qOurs] (5.636,-1.760) rectangle (7.479,-1.640);
\node[qnumtl,minimum size=7.5pt,font=\sffamily\fontsize{5}{6}\selectfont\bfseries] at (5.496,-1.700) {3};
\node[anchor=west,inner sep=1pt,text=qOurs!85!black] at (10.800,-1.700) {\textbf{3}\, 32--38\,s \textperiodcentered{} 6\,s};
\draw[qMuted!70,line width=0.35pt] (1.950,-1.820) -- (1.950,-1.870) node[anchor=north,text=qMuted,inner sep=1pt] {20\,s};
\draw[qMuted!70,line width=0.35pt] (3.486,-1.820) -- (3.486,-1.870) node[anchor=north,text=qMuted,inner sep=1pt] {25\,s};
\draw[qMuted!70,line width=0.35pt] (5.021,-1.820) -- (5.021,-1.870) node[anchor=north,text=qMuted,inner sep=1pt] {30\,s};
\draw[qMuted!70,line width=0.35pt] (6.557,-1.820) -- (6.557,-1.870) node[anchor=north,text=qMuted,inner sep=1pt] {35\,s};
\draw[qMuted!70,line width=0.35pt] (8.093,-1.820) -- (8.093,-1.870) node[anchor=north,text=qMuted,inner sep=1pt] {40\,s};
\draw[qMuted!70,line width=0.35pt] (9.629,-1.820) -- (9.629,-1.870) node[anchor=north,text=qMuted,inner sep=1pt] {45\,s};
\end{tikzpicture}
\par\vspace{3pt}
\begin{qcigo}
\qstep{1}{{\color{qText}``around 35-45 seconds, the person brings their hand to the front where a phone would be [\ldots] \qhl{I don't see anything explicitly showing the phone being taken out}''}\par\vspace{2pt}{\qS\color{qMuted}span stated: 35--45\,s, IoU 0.36}}{\qlook{1}{30--48\,s}{36 frames returned}\par\vspace{2.5pt}\qfr{\qF}{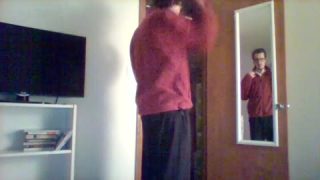}{30\,s}{0}\hspace{\qgap}\qfr{\qF}{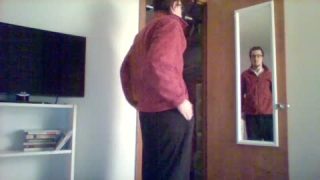}{35\,s}{1}\hspace{\qgap}\qfr{\qF}{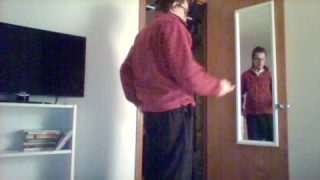}{37\,s}{1}\hspace{\qgap}\qfr{\qF}{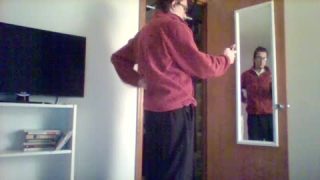}{39\,s}{1}}{1}
\qstep{2}{{\color{qText}``At 35.00s: The person puts their hand in their pocket. [\ldots] \qhl{At 36.00s: The person takes their hand out of their pocket and holds it up as if using a device.}''}\par\vspace{2pt}{\qS\color{qMuted}span stated: 35.56--37.2\,s, IoU 0.33}}{\qlook{2}{25--37\,s}{25 frames returned}\par\vspace{2.5pt}\qfr{\qF}{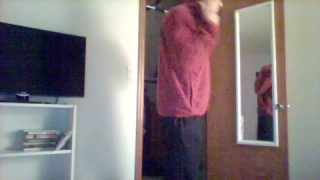}{26\,s}{0}\hspace{\qgap}\qfr{\qF}{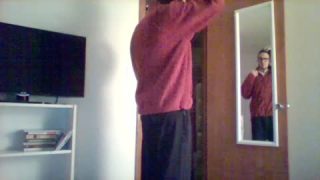}{29\,s}{0}\hspace{\qgap}\qfr{\qF}{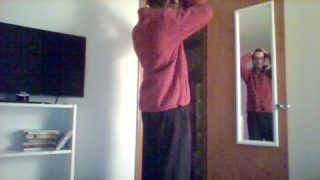}{32\,s}{0}\hspace{\qgap}\qfr{\qF}{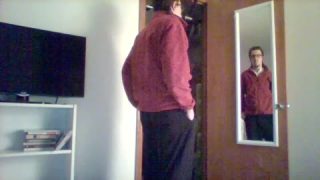}{35.5\,s}{1}}{1}
\qstep{3}{{\color{qText}``\qhl{the most likely timeframe for ``taking out their phone'' is between 34.50s and 37.00s.}''}\par\vspace{2pt}{\qS\color{qMuted}span stated: 34.5--37\,s, IoU 0.50}}{\qlook{3}{32--38\,s}{13 frames returned}\par\vspace{2.5pt}\qfr{\qF}{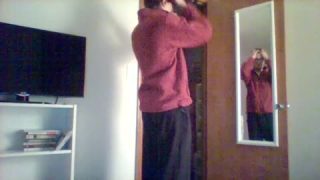}{33\,s}{0}\hspace{\qgap}\qfr{\qF}{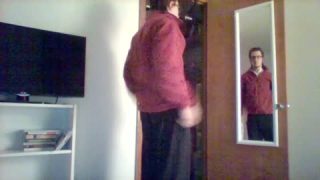}{34.5\,s}{1}\hspace{\qgap}\qfr{\qF}{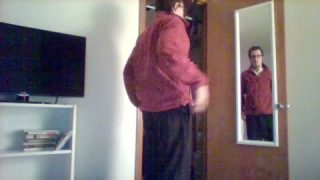}{36.5\,s}{1}\hspace{\qgap}\qfr{\qF}{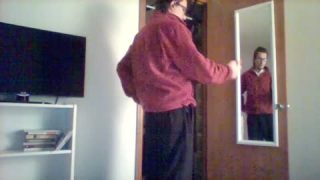}{37.5\,s}{1}}{1}
\qstepw{4}{{\color{qText}``In frame 36.50s, the person is holding something in their hand, which appears to be a phone.''}\par\vspace{3pt}\qstopchip\hspace{4pt}\qfinal{\qiou{qOk}{34--39.5\,s}{0.91}}}{0}
\end{qcigo}
\par\vspace{3pt}
\begin{qbase}{VideoTemp-o3}
\qbstep{1}{{\color{qText}``At 39 seconds, they are holding something in their right hand, which could be a phone. [\ldots] \qerr{The action of taking out the phone seems to begin at 39 seconds, as the person reaches for it, and continues until the end of the video at 47 seconds}''}}{\qoverview{overview frames}\par\vspace{2.5pt}\qfr{\qF}{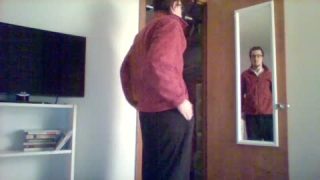}{35\,s}{1}\hspace{\qgap}\qfr{\qF}{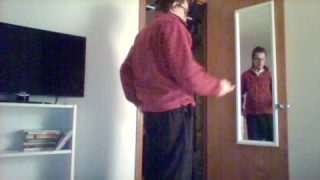}{37\,s}{1}\hspace{\qgap}\qfr{\qF}{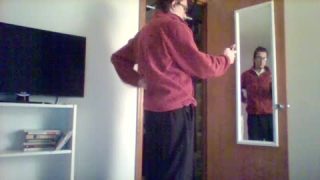}{39\,s}{1}\hspace{\qgap}\qfr{\qF}{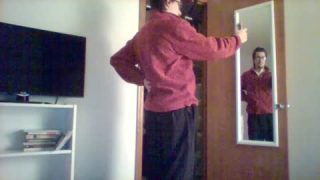}{43\,s}{0}\par\vspace{4pt}\qstopb\hspace{4pt}\qfinal{\qiou{qBad}{39--47\,s}{0.00}}}{0}
\end{qbase}
\end{qexample}
\caption{\textbf{Coarse-to-fine search (temporal grounding).} This example shows the same narrowing in temporal grounding. CIGO's windows shrink from 18 to 12 to 6\,s around the moment the phone is taken out, and its predicted span improves from IoU 0.36 to 0.91. VideoTemp-o3 answers without a call and starts the event when the phone is already in hand.}
\label{fig:qual-grounding}
\end{figure}
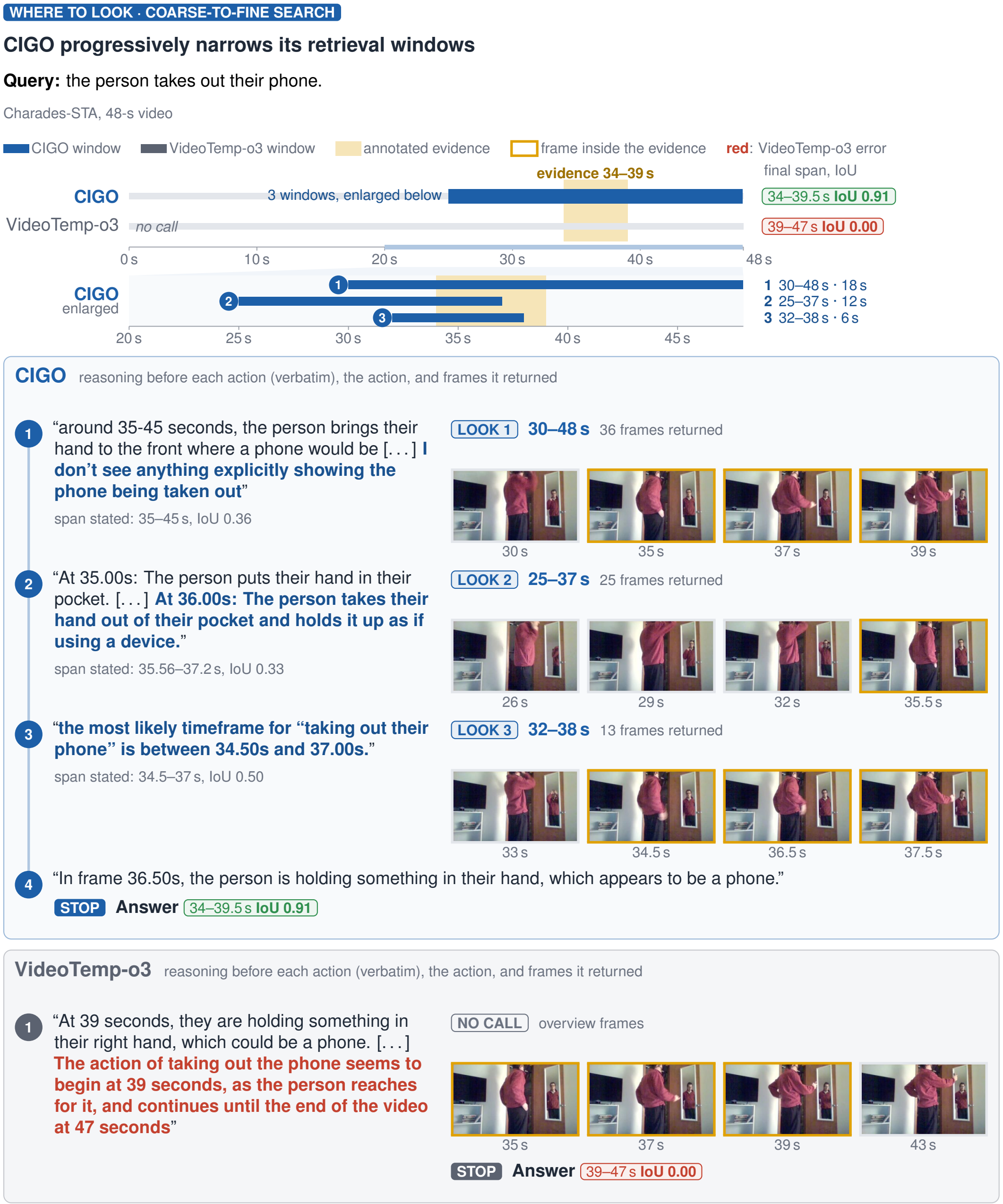

\emph{Adaptive stopping.} Intuitively, an agent should avoid unnecessary retrieval when the overview contains sufficient evidence to answer the question. We observe that \ours directly answers in this case (Figure~\ref{fig:qual-stop}) and retrieves additional evidence when needed (Figures~\ref{fig:qual-correct}--\ref{fig:qual-grounding}). In contrast, Video-o3 initiates a single tool call in each of the multiple-choice examples in Figures~\ref{fig:qual-stop}--\ref{fig:qual-search}.

\emph{Verification and self-correction.} We further find that when \ours is unsure about the answer given the existing context, it initiates additional retrieval for verification, and is capable of revising its previous belief when more definitive evidence is retrieved. In Figure~\ref{fig:qual-correct}, \ours recognizes that its first clip lacks the decisive moment, so it retrieves another clip and revises its answer once the evidence is clear, whereas Video-o3 commits to a hallucinated answer after a single call.

\paragraph{Where to look.}

\emph{Targeted retrieval.} Ideally, when the key event is present in the overview, the video agent should also be able to pinpoint its location and zoom in accurately and efficiently. In Figure~\ref{fig:qual-targeted}, \ours retrieves a window covering the ground-truth segment in a single tool call, whereas Video-o3 retrieves a segment irrelevant to the question.

\emph{Coarse-to-fine search.} When the overview does not indicate where the relevant evidence is, an ideal agent should  narrow down the search range to the most probable region through reasoning. We observe that \ours first retrieves a broad temporal window and then progressively narrows its retrieval windows. This behavior appears in both question answering (Figure~\ref{fig:qual-search}) and temporal grounding, where successive windows sharpen the predicted span (Figure~\ref{fig:qual-grounding}). In contrast, Video-o3 makes a single tool call and VideoTemp-o3 answers without any tool call in these examples.

\paragraph{Why \ours learns these behaviors.}

\ours is trained only to compare the marginal value of a single tool call. However, we find that beyond learning when and where to look, \ours develops multi-step behaviors such as self-correction and coarse-to-fine search, without curated demonstrations or long-horizon rollouts during training. We hypothesize that these behaviors arise from the training objective, which assesses the marginal value of additional retrieval at each turn, given the current context. After an initial retrieval, if the agent is still uncertain about the answer or if the newly retrieved evidence conflicts with the agent's current belief, the agent may obtain the highest information potential by retrieving additional evidence or revising its answer based on the evidence, which leads to verification and self-correction. Similarly, when the location of the event is uncertain, a broad retrieval window may offer the largest expected information gain and help the agent identify the narrower interval containing the relevant evidence, which could teach the model coarse-to-fine search.

\begin{figure}[p]
\centering
\begin{qexample}
\qhead{FAILURE CASE}{The correct window, misread}
{\qB\textbf{Q:} What interactions occurred between the girl and the doll during 08:14-08:33?}\par\vspace{1pt}
{\qB\renewcommand{\arraystretch}{0.95}\begin{tabular}{@{}p{0.495\linewidth}@{\hspace{0.01\linewidth}}p{0.495\linewidth}@{}}\textcolor{qOk}{\bfseries A.~The doll spoke to the audience and the girl} & B.~The girl and the doll argued\\ C.~The girl and the doll danced together & D.~The girl and the doll sang together\end{tabular}}\par
\vspace{1.5pt}{\qS\color{qMuted}LVBench, 34-min video}\par
\vspace{3pt}\qlegend{Video-o3}\par\vspace{1pt}
\begin{tikzpicture}[x=1cm,y=1cm,font=\sffamily\qS]
\fill[qEv!28] (4.041,-0.630) rectangle (4.121,0.230);
\node[anchor=south,text=qEv!70!black,font=\sffamily\qS\bfseries,inner sep=1pt] at (4.081,0.210) {evidence 8:14--8:33};
\node[anchor=south west,text=qMuted,inner sep=1pt] at (10.800,0.210) {answer, correct rollouts};
\node[anchor=east,inner sep=1pt,text=qOurs,font=\sffamily\qB\bfseries] at (1.850,0.000) {CIGO};
\fill[qRail] (1.950,-0.045) rectangle (10.550,0.045);
\fill[qOurs] (4.040,-0.100) rectangle (4.124,0.100);
\node[anchor=west,inner sep=1pt,text=qOurs!85!black] at (4.164,0.000) {8:14--8:34};
\node[anchor=west,inner sep=0pt] at (10.800,0.000) {\qans{qBad}{C}{\xmark}\,{\qS\color{qMuted} 1/4}};
\node[anchor=east,inner sep=1pt,text=qBase,font=\sffamily\qB] at (1.850,-0.420) {Video-o3};
\fill[qRail] (1.950,-0.465) rectangle (10.550,-0.375);
\fill[qBase] (5.395,-0.520) rectangle (5.475,-0.320);
\node[anchor=west,inner sep=1pt,text=qBase!85!black] at (5.515,-0.420) {13:34--13:53};
\node[anchor=west,inner sep=0pt] at (10.800,-0.420) {\qans{qOk}{A}{\cmark}\,{\qS\color{qMuted} 4/4}};
\draw[qMuted!70,line width=0.35pt] (1.950,-0.710) -- (10.550,-0.710);
\draw[qMuted!70,line width=0.35pt] (1.950,-0.710) -- (1.950,-0.760) node[anchor=north,text=qMuted,inner sep=1pt] {0};
\draw[qMuted!70,line width=0.35pt] (4.489,-0.710) -- (4.489,-0.760) node[anchor=north,text=qMuted,inner sep=1pt] {10\,min};
\draw[qMuted!70,line width=0.35pt] (7.029,-0.710) -- (7.029,-0.760) node[anchor=north,text=qMuted,inner sep=1pt] {20\,min};
\draw[qMuted!70,line width=0.35pt] (9.568,-0.710) -- (9.568,-0.760) node[anchor=north,text=qMuted,inner sep=1pt] {30\,min};
\draw[qMuted!70,line width=0.35pt] (10.550,-0.710) -- (10.550,-0.760) node[anchor=north west,text=qMuted,inner sep=1pt] {33:52};
\end{tikzpicture}
\par\vspace{3pt}
\begin{qcigo}
\qstep{1}{{\color{qText}``\qhl{the specific time range between 8:14 and 8:33 (494-513 seconds)}''}}{\qlook{1}{8:14--8:34}{40 frames returned}\par\vspace{2.5pt}\qfr{\qF}{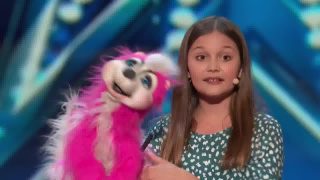}{8:18}{1}\hspace{\qgap}\qfr{\qF}{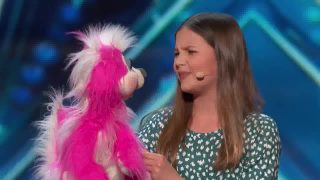}{8:24}{1}\hspace{\qgap}\qfr{\qF}{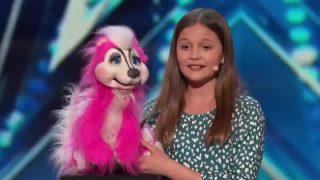}{8:29}{1}\hspace{\qgap}\qfr{\qF}{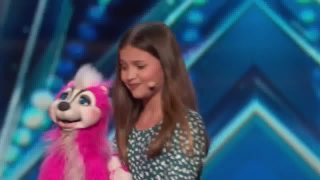}{8:33}{1}}{1}
\qstepw{2}{{\color{qText}``She's speaking into a microphone, holding the doll close to her face [\ldots] \qhl{However, there's no clear visual evidence of the doll speaking, arguing, dancing, or singing with the girl.}''}\par\vspace{3pt}\qstopchip\hspace{4pt}\qfinal{\qans{qBad}{C}{\xmark}\hspace{4pt}{\qS\color{qMuted}1/4 rollouts correct, 1--2 calls}}}{0}
\end{qcigo}
\par\vspace{3pt}
\begin{qbase}{Video-o3}
\qbstep{1}{{\color{qText}``To determine the interactions between the girl and the doll during the specified time frame, I need to locate the segment where they are both present and observe their actions.''}}{\qlookbad{1}{13:34--13:53}{40 frames returned}\par\vspace{1.5pt}{\qS\color{qBad}\bfseries 08:14--08:33 read as 814--833\,s}\par\vspace{2.5pt}\qfr{\qF}{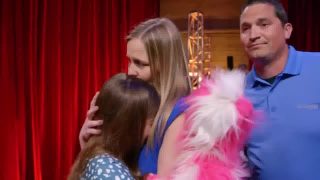}{13:36}{0}\hspace{\qgap}\qfr{\qF}{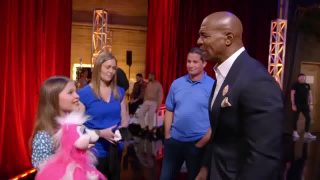}{13:41}{0}\hspace{\qgap}\qfr{\qF}{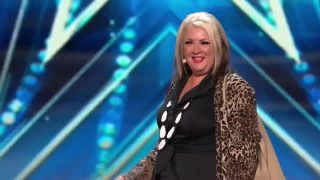}{13:46}{0}\hspace{\qgap}\qfr{\qF}{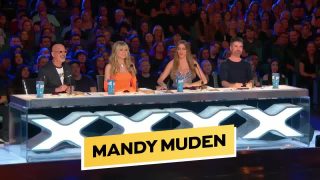}{13:51}{0}}{1}
\qbstepw{2}{{\color{qText}``The video shows the girl holding the pink doll and interacting with it. \qerr{At one point, the doll appears to speak or perform, as indicated by the girl's reactions and the doll's animated movements.}''}\par\vspace{3pt}\qstopb\hspace{4pt}\qfinal{\qans{qOk}{A}{\cmark}\hspace{4pt}{\qS\color{qMuted}4/4 rollouts correct, 1 call in all}}}{0}
\end{qbase}
\end{qexample}
\caption{\textbf{Failure case.} CIGO retrieves a clip covering the full annotated interval. However, the evidence that the puppet speaks is conveyed through audio, which is unavailable to the agent. CIGO finds insufficient visual evidence to support any of the options and answers incorrectly.   Video-o3 interprets 08:14 as 814\,s and retrieves the scene after the performance, so its correct answer is not supported by the retrieved clip.}
\label{fig:qual-failure}
\end{figure}

\section{Prompt Templates}
\label{app:prompts}

Figure~\ref{fig:prompt_system_user} presents the  prompt templates used during training and evaluation. The same system prompt, user question prompt, and tool response prompt are used in both settings. The system prompt (\Cref{prompt:system-prompt}) specifies  the tool schema and the interaction protocol.
The user question prompt  follows the overview frames and specifies their sampling density.
Each tool call response  includes the retrieved frames, the requested temporal interval, the sampling density, and intervals retrieved so far, and whether additional tool calls are permitted.  
Once the tool call budget is exhausted, the agent receives the instruction to answer. 
During evaluation, if the agent reaches the turn limit without answering, it will also receive a final prompt instructing it to answer.

\begin{figure}[p]
\centering

\begin{promptbox}{System Prompt}
\label{prompt:system-prompt}
You are a video reasoning assistant. You are given a uniformly sampled overview of a video and a question about it. You may retrieve additional frames from any time range before answering.

\smallskip
\# Tools

\smallskip
You may call one or more functions to assist with the user query.

\smallskip
You are provided with function signatures within \xo{tools}\xc{tools} XML tags:\\
\xo{tools}\\
{\ttfamily\scriptsize \{\qq{type}: \qq{function}, \qq{function}: \{\qq{name}: \qq{get\_video\_clip\_frame}, \qq{description}: \qq{Inspect a time range of the video closely. Returns up to 64 frames evenly spaced across [start\_time, end\_time]; the video is stored at 2 frames per second, so a range shorter than 32 seconds returns 2 frames for each of its seconds. A narrow range therefore comes back densely sampled, while a range covering the whole video returns the same overview you already hold.}, \qq{parameters}: \{\qq{type}: \qq{object}, \qq{properties}: \{\qq{start\_time}: \{\qq{type}: \qq{number}, \qq{description}: \qq{The start time (in seconds) of the video segment, keeping two decimal places.}\}, \qq{end\_time}: \{\qq{type}: \qq{number}, \qq{description}: \qq{The end time (in seconds) of the video segment, keeping two decimal places.}\}\}, \qq{required}: [\qq{start\_time}, \qq{end\_time}]\}\}\}}\\
\xc{tools}

\smallskip
For each function call, return a json object with function name and arguments within \tcall{\textless tool\_call\textgreater}\tcall{\textless /tool\_call\textgreater} XML tags:\\
\tcall{\textless tool\_call\textgreater}\\
{\ttfamily\scriptsize \{\qq{name}: \textless function-name\textgreater, \qq{arguments}: \textless args-json-object\textgreater\}}\\
\tcall{\textless /tool\_call\textgreater}\\
\# Procedure

\smallskip
Each step is one \tthink{\textless think\textgreater} \tthink{\textless /think\textgreater} block followed by exactly one \tcall{\textless tool\_call\textgreater} \tcall{\textless /tool\_call\textgreater} or one \tans{\textless answer\textgreater} \tans{\textless /answer\textgreater}.

\smallskip
If the observations you currently hold do not yet show a visual detail that is essential to answering, name the time range that would contain that detail and call get\_video\_clip\_frame on it to observe that range in fine detail.

\smallskip
i.e.\ \ \tthink{\textless think\textgreater} \textit{...} \tthink{\textless /think\textgreater}\tcall{\textless tool\_call\textgreater} \textit{...} \tcall{\textless /tool\_call\textgreater}

\smallskip
Once you believe you have observed all the video clues that help you answer the question, and are able to integrate the existing clues to give the correct answer, put the correct answer within the \tans{\textless answer\textgreater} and \tans{\textless /answer\textgreater} tags and stop.

\smallskip
i.e.\ \ \tthink{\textless think\textgreater} \textit{...} \tthink{\textless /think\textgreater}\tans{\textless answer\textgreater} \textit{...} \tans{\textless /answer\textgreater}

\smallskip
All timestamps refer to the full video, lie within its duration, and are written to two decimal places.

\smallskip
The user message states a tool budget. This is the maximum number of tool calls allowed for the entire question. You must not exceed it: once the remaining budget reaches zero you must answer.

\smallskip
\# Answer format

\smallskip
You must output exactly one \tans{\textless answer\textgreater} \tans{\textless /answer\textgreater} block and it must be the last thing you produce.

\smallskip
For a multiple-choice question, put only the option letter inside the answer tags, e.g.\ \tans{\textless answer\textgreater}C\tans{\textless /answer\textgreater}.

\smallskip
For a temporal grounding question, put only the start and end time in seconds inside the answer tags, e.g.\ \tans{\textless answer\textgreater}The event happens in 24.30 - 30.42 seconds.\tans{\textless /answer\textgreater}.

\smallskip
Otherwise follow exactly the answer format requested in the question.
\end{promptbox}

\caption{\textbf{Prompt templates used during training and evaluation (continued on the next page)}. The \texttt{\# Tools} block and the \tcall{\textless tool\_call\textgreater} format follow the Qwen3-VL chat template.}
\label{fig:prompt_system_user}
\end{figure}

\begin{figure}[p]
\centering

\begin{promptbox}{User Question Prompt}
\label{prompt:user-question-prompt}
\tvid{\textless video\textgreater}{\color{gray}\,\textit{(\ph{total\_frames} overview frames, each preceded by its timestamp token \textless\ph{t} seconds\textgreater\ and stamped with it in the pixels)}}\\
The frames above are the global context of the video: the full video uniformly sampled at \ph{sample\_fps:.2f} fps, \ph{total\_frames} frames spanning 0.00s to \ph{max\_duration:.2f}s, one frame every \ph{frame\_interval:.2f}s. An event shorter than about \ph{frame\_interval:.2f}s can fall entirely between two of these frames.

\smallskip
User Question:\\
\ph{question}
\end{promptbox}

\begin{promptbox}{Question Text for Multiple-Choice and Temporal Grounding}
\label{prompt:questio-text}
\textbf{Multiple choice.}\ \ \ph{question}\\
A. \ph{option A}\\
B. \ph{option B}\\
\textit{...}

\smallskip
\textbf{Temporal grounding.}\ \ Please find the visual event described by a sentence in the video, determining its starting and ending times. The format should be: 'The event happens in the start time - end time'. For example, The event 'person turn a light on' happens in the 24.30 - 30.42 seconds. Now I will give you the textual sentence: \ph{query}. Please return its start time and end time.
\end{promptbox}

\begin{promptbox}{Tool Call Emitted by the Model}
\label{prompt:tool-call-request}
\tthink{\textless think\textgreater}\textit{\color{thinkc}your reasoning, naming the missing detail and where it should be}\tthink{\textless /think\textgreater}\\
\tcall{\textless tool\_call\textgreater}\\
{\ttfamily\scriptsize \{\qq{name}: \qq{get\_video\_clip\_frame}, \qq{arguments}: \{\qq{start\_time}: \ph{start}, \qq{end\_time}: \ph{end}\}\}}\\
\tcall{\textless /tool\_call\textgreater}
\end{promptbox}

\begin{promptbox}{Tool Response Prompt (calls remain)}
\label{prompt:tool-call-response-tool-remain}
\ttr{\textless tool\_response\textgreater}\\
\tvid{\textless video\textgreater}{\color{gray}\,\textit{(\ph{n\_frames} frames from \ph{start\_time} to \ph{end\_time}, each preceded by its absolute timestamp token and stamped with it in the pixels)}}\\
Fine-grained Observation \ph{obs\_idx} - \ph{start\_time:.2f}s to \ph{end\_time:.2f}s, \ph{n\_frames} frames, one every \ph{clip\_interval:.2f}s.\\
Retrieved so far: \ph{retrieved\_windows}\\
Next step: You may answer or call another tool in this round.\\
\ttr{\textless /tool\_response\textgreater}
\end{promptbox}

\begin{promptbox}{Tool Response Prompt (no calls remain)}
\label{prompt:tool-call-response-no-tool-remain}
\ttr{\textless tool\_response\textgreater}\\
\tvid{\textless video\textgreater}{\color{gray}\,\textit{(as above)}}\\
Fine-grained Observation \ph{obs\_idx} - \ph{start\_time:.2f}s to \ph{end\_time:.2f}s, \ph{n\_frames} frames, one every \ph{clip\_interval:.2f}s.\\
Retrieved so far: \ph{retrieved\_windows}\\
Next step: You must answer in this round; no calls remain.\\
\ttr{\textless /tool\_response\textgreater}
\end{promptbox}

\end{figure}

\end{document}